\documentclass[english,a4paper,12pt]{article}

\usepackage{amsxtra, amsfonts, amssymb, amstext, amsmath, mathtools}
\usepackage{hyperref}
\usepackage{amsthm}
\usepackage{booktabs}
\usepackage{nicefrac}
\usepackage{xspace}
\usepackage{url}
\usepackage{graphics,color}
\usepackage[algo2e,ruled,vlined,linesnumbered]{algorithm2e}\SetArgSty{upshape}
\usepackage{algcompatible}
\usepackage{algorithm}
\usepackage{wrapfig}
\usepackage{lmodern}
\usepackage{placeins}

\renewcommand{\algorithmicrequire}{\textbf{Input:}}
\renewcommand{\algorithmicensure}{\textbf{Output:}}

\usepackage[utf8]{inputenc}
\usepackage{xspace}
\usepackage{amsmath,amsthm,amssymb,mathtools}
\usepackage{lmodern}

\usepackage[algo2e,ruled,vlined,linesnumbered]{algorithm2e}

\usepackage{xcolor}
\usepackage{tikz}
\usepackage{graphicx}
\usepackage{xcolor}
\newcommand{\jl}[1]{#1}

\allowdisplaybreaks[4]
\newtheorem{theorem}{Theorem}
\newtheorem{lemma}[theorem]{Lemma}
\newtheorem{corollary}[theorem]{Corollary}
\newtheorem{definition}[theorem]{Definition}
\usepackage{amsthm}

\newcommand{\NSGA}{\mbox{NSGA-II}\xspace}
\newcommand{\NSGAT}{\mbox{NSGA-III}\xspace}
\newcommand{\SMS}{\mbox{SMS-EMOA}\xspace}
\newcommand{\SPEA}{\mbox{SPEA2}\xspace}
\newcommand{\MOD}{\mbox{MOEA/D}\xspace}
\newcommand{\OMM}{\textsc{OneMinMax}\xspace}
\newcommand{\MEI}{\textsc{MEI}\xspace}

\newcommand{\omm}{\textsc{OMM}\xspace}

\newcommand{\cocz}{\textsc{COCZ}\xspace}
\newcommand{\ojzj}{\textsc{OJZJ}\xspace}

\newcommand{\lptno}{\textsc{LPTNO}\xspace}

\newcommand{\N}{\ensuremath{\mathbb{N}}} 

\newcommand{\eps}{\varepsilon}

\newcommand{\BV}{\mathrm{BV}}
\newcommand{\LF}{\textsc{LF}}

\title{Proven Approximation Guarantees for the MOEA/D Multi-Objective Optimizer}
\author{
Jialin Tu\textsuperscript{1},
Weijie Zheng\textsuperscript{1,2}\thanks{Corresponding author.},
Benjamin Doerr\textsuperscript{3}
\\[0.7em]
\parbox{0.97\textwidth}{\centering\small \textsuperscript{1}School of Computer Science and Technology, State Key Laboratory of Smart Farm Technologies and Systems, International Research Institute for Artificial Intelligence, Harbin Institute of Technology, Shenzhen, China\\
\textsuperscript{2}Pengcheng Laboratory, Shenzhen, China\\
\textsuperscript{3}Laboratoire d'Informatique (LIX), CNRS, \'Ecole Polytechnique, Institut Polytechnique de Paris, Palaiseau, France\\
tujialin@stu.hit.edu.cn, zhengweijie@hit.edu.cn, doerr@lix.polytechnique.fr}
}
\date{}

\begin{document}
\sloppy
\maketitle

\begin{abstract}
Recent theoretical advances have established approximation guarantees for the multiobjective evolutionary algorithms (MOEAs) of popular non-dominated sorting series. However, no such systematic analysis for the standard MOEA/D, another mainstream MOEA framework, is established. This work fills this gap by analyzing how the MOEA/D with two canonical decomposition methods achieves an $\eps$-approximation of the Pareto front of the \LF$_\eps'$ benchmark. \jl{We prove that the conditional expected runtime bounds under both decomposition methods are asymptotically smaller than the existing $O(n^2 \log n)$ bound established for popular non-dominated sorting MOEAs}, like the NSGA-II, NSGA-III, SMS-EMOA, and SPEA2. Specifically, we prove that the expected number of function evaluations needed \jl{typically} by the MOEA/D to attain such an approximation is $\Theta(n\log^2 n)$ for weighted-sum decomposition (using $\Theta(\log n)$ subproblems) and $\Theta(n^{3/2}\log^2 n)$ for Tchebycheff decomposition (using $\Theta(\sqrt n\log n)$ subproblems).
\end{abstract}

\section{Introduction}
Multi-objective evolutionary algorithms (MOEAs) are widely used in practice. Recently, rigorous runtime results concerning the time required for popular MOEAs to cover the Pareto fronts of specific problems have been successively established. These include non-dominated sorting-based algorithms (such as the NSGA-II, NSGA-III, SMS-EMOA, and SPEA2~\cite{ZhengLD22,ZhengD23aij,WiethegerD23,OprisDNS24,BianZLQ25,RenBLQ24}) and decomposition-based algorithms (such as the MOEA/D~\cite{LiZZZ16}). In practical applications, however, practitioners are primarily concerned with whether an algorithm can effectively approximate an unknown Pareto front and the time required to achieve such an approximation. Consequently, the field of multi-objective evolutionary computation theory has begun to investigate the approximation capabilities and performance of these popular algorithms.

Zheng and Doerr~\cite{ZhengD22gecco,ZhengD25approx} first constructed potential degradation scenarios for the original NSGA-II in approximating the Pareto front. They further showed that a sequential update strategy for the crowding distance or a $(\mu+1)$ steady-state framework overcomes the drawbacks of the original algorithm, and attains an approximation with a maximum empty interval (\MEI) of at most $\max\left\{\frac{2n}{N-3},1\right\}$ on the \OMM benchmark in expected $O(Nn\log n)$ fitness evaluations. Deng, Zheng, and Doerr~\cite{DengZD25} established the first approximation guarantees for the NSGA-III, proving that by setting the population size equal to the number of reference points $N=N_r$, NSGA-III achieves an approximation with an MEI of at most $\left\lceil\frac{(5-2\sqrt 2)n}{N-1}\right\rceil$ on the \OMM Pareto front in expected $O(Nn^c\log n), c=\left\lceil\frac{2(2-\sqrt 2)n}{N-1}\right\rceil$ evaluations. Alghouass et al.~\cite{AlghouassDKL25} analyzed the approximation capability of SPEA2, proving that a steady-state SPEA2 efficiently computes an optimal approximation on the OMM Pareto front in $O(\mu^2n\log\mu\log n)$ expected evaluations. In contrast to the at least exponential runtime of the toy GSEMO algorithm~\cite{HorobaN09}, Li et al.~\cite{LiZZD25} proved an expected runtime of $O(n^2 \log n)$ for the \NSGA (with sequential update), the \NSGAT, the \SMS, and the \SPEA to reach an $\eps$-approximation of the Pareto front for the \LF$_{\eps}'$ benchmark.

Till now, no systematic approximation guarantees have been established for the standard \MOD (see the literature review of the existing runtime results for the \MOD in Section~\ref{ssec:existing-moead-runtime}).

\textbf{Our contributions.} This work fills this gap by analyzing how the MOEA/D framework, using two canonical decomposition methods, achieves an $\eps$-approximation of the Pareto front for the \LF$_{\eps}'$ benchmark. For the weighted-sum decomposition (into $H+1$ subproblems), we prove that with \(H=\Omega(\log n)\cap O(n^\gamma)\) for any constant $\gamma>0$, conditional on an event that happens with probability $1-o(1)$, the \MOD reaches an additive \(\varepsilon\)-approximation of \(\LF'_\varepsilon\) in an expected runtime of \(O(Hn\log n)\), see Theorem~\ref{theo:MOEAD-runtime}. Thus with the optimal number of subproblems,  we obtain an expected runtime of $O(n\log^2n)$ (conditional on a high-probability event) for the weighted-sum decomposition. For the Tchebycheff decomposition (into $H+1$ subproblems), we prove an expected runtime of $O(Hn\log n)$ (conditional on an event that happens with probability $1-o(1)$) for \(H=\Omega(\sqrt n\log n)\cap O(n^\alpha)\) for any constant $\alpha>1/2$, and thus an expected runtime of $O(n^{3/2}\log^2 n)$ when $H=\Theta(\sqrt n\log n)$, see Theorem~\ref{thm:tch-runtime}.

Additionally, we prove a matching runtime lower bound of $\Omega(Hn\log n)$ for the \MOD to reach an $\eps$-approximation of the Pareto front for the \LF$_{\eps}'$ benchmark, see Theorem~\ref{theo:ws-tch-lower-bound} and Corollary~\ref{cor:conditional-expect-ws-tch-lower-bound}. Together with the above upper bounds, we obtain runtimes of $\Theta(n\log^2n)$ and $\Theta(n^{3/2}\log^2 n)$. \jl{We note that both results improve on the $O(n^2\log n)$ upper bound proved for the \NSGA, \NSGAT, \SMS, and \SPEA to obtain an $\eps$-approximation~\cite{LiZZD25}.} We also note that this is the first matching runtime bound for the MOEA/D framework (see the literature review of the existing runtime results for the \MOD in Section~\ref{ssec:existing-moead-runtime}).

As a side result, our technique also yields a tighter bound for the \MOD with Tchebycheff decomposition than the existing ones. This technique considers the process before $z^*$ becomes fixed and is originally used to prove the upper bound. For instance, for the \OMM benchmark, our approach gives an expected runtime of $O(n^{3/2}\log^2 n)$, tighter than the previous $O(n^2\log n)$ in~\cite{LiZZZ16}).

The remainder of this paper is organized as follows. Section~\ref{sec:pre} introduces the preliminaries and provides a literature review on the runtime analysis of MOEA/D. The upper bounds on the runtime of MOEA/D using the weighted-sum and Tchebycheff decompositions are presented in Sections~\ref{sec:weighted-sum} and~\ref{sec:tchebycheff}, respectively. Section~\ref{sec:high-pro-lower-bound} establishes the lower bound on the runtime of MOEA/D. Section~\ref{sec:con} concludes the paper with a summary of our findings.

\section{Preliminaries}\label{sec:pre}
In this section, we will introduce the basic concepts, the problem that will be analyzed in this work, the \MOD, and the existing runtime results of the \MOD.

\subsection{\texorpdfstring{Bi-Objective Optimization and Additive \(\varepsilon\)-Approximation}{Bi-Objective Optimization and Additive Epsilon-Approximation}}
The evolutionary theory community usually considers pseudo-Boolean bi-objective optimization, that is, to maximize \(f=(f_1, f_2):\{0,1\}^n\to\mathbb{R}^2\) with $n$ the problem size.
For two solutions \(x, y\in \{0,1\}^n\), we say that \(x\) \emph{weakly dominates} \(y\), denoted by \(x\succeq y\), if for all $i\in\{1,2\}$, \(f_i(x)\ge f_i(y)\). We say that \(x\) \emph{dominates} \(y\), denoted by \(x\succ y\), if \(x\succeq y\) and there is $i\in\{1,2\}$, \(f_i(x)> f_i(y)\). A solution \(x\in \{0,1\}^n\) is called Pareto optimal if there is no \(y \in \{0,1\}^n\) such that \(y\succ x\). The set of all Pareto-optimal solutions is called the Pareto set and is denoted by
\[
S^*:=\left\{x\in\{0,1\}^n\;\middle|\;
\nexists\, y\in\{0,1\}^n\text{ s.t. }y\succ x
\right\}.
\]
The corresponding set of objective vectors is called the Pareto front and is denoted by
\[
F^*:=\left\{f(x)\mid x\in S^*\right\}.
\]

As in~Laumanns et al.~\cite{LaumannsTDZ02}, we call a set of objective vectors \(U\) an additive \(\varepsilon\)-approximation of the Pareto front if and only if, for every $u^*\in F^*$, there exists a vector \(u\in U\) such that \(u_i+\varepsilon\ge u_i^*, \forall i\in\{1,2\}\). Without loss of clarity, we shall also call a set of search points $P$ an additive $\eps$ approximation if $f(P)$ is an additive $\eps$-approximation to the Pareto front. In the following, we use \([a..b]\) to denote \(\{a,a+1,\cdots,b\}\) for \(a,b\in \mathbb{N}\) and \(a\le b\).

\subsection{The LargeFront Benchmark}
\label{sec:largefront}
The LargeFront benchmark is proposed by Horoba and Neumann~\cite{HorobaN09} to study how MOEAs approximate the Pareto front with an exponentially large size. There are two variants, and following recent analyses of the popular MOEAs~\cite{LiZZD25}, this work will discuss the additive variant \(LF'_{\varepsilon}\), defined as follows.

\begin{definition}[\cite{HorobaN09}]
\label{def:largefront}
Let \(n\in\mathbb N\) be even, $n'=n/2$, and \(\varepsilon>0\).
The function
\[
LF'_{\varepsilon}(x)=\left(LF'_{\varepsilon,1}(x),LF'_{\varepsilon,2}(x)\right):
\{0,1\}^n\to\mathbb R^2
\]
is defined by
\[
LF'_{\varepsilon,1}(x):=
\begin{cases}
\left(2|x'|_1+2^{-n/2}\BV(x'')\right)\cdot\varepsilon,
& \min\{|x'|_1,|x'|_0\}\ge \sqrt n,\\
2|x'|_1\cdot\varepsilon,
& \text{otherwise},
\end{cases}
\]
\[
LF'_{\varepsilon,2}(x):=
\begin{cases}
\left(2|x'|_0+2^{-n/2}\BV(\overline{x''})\right)\cdot\varepsilon,
& \min\{|x'|_1,|x'|_0\}\ge \sqrt n,\\
2|x'|_0\cdot\varepsilon,
& \text{otherwise},
\end{cases}
\]
where \(x'\) and \(x''\) are the prefix and suffix of length \(n/2\) of \(x\), \(\overline{x''}\) denotes the bitwise complement of \(x''\),
\(|\cdot|_1\) and \(|\cdot|_0\) denote the number of ones and the number of
zeros in this bitstring respectively, and \(BV(y):\{0,1\}^{{m}}\to\mathbb R\)
is defined by \(BV(y)=\sum_{i=1}^{m}2^{{m}-i}y_i,\)
computing the decimal value of the \({m}\)-bit binary number \(y\).
\end{definition}

\begin{lemma}[\cite{HorobaN09}]
\label{lem:LF-pareto-optimal}
The Pareto set of \(\LF'_{\varepsilon}\) is
\(S^*=\{0,1\}^n\). Moreover, its Pareto front is
\[
\begin{aligned}
F^*=\Bigl\{
&\bigl((2k+2^{-n/2}\alpha)\varepsilon,\,
(n-2k+2^{-n/2}(2^{n/2}-1-\alpha))\varepsilon\bigr)
\\
&\;\Bigm|\;
k\in\left[0..n/2\right],\
\alpha\in\left[0..2^{n/2}-1\right]
\Bigr\},
\end{aligned}
\]
where \(\alpha=0\) for \(k<\sqrt n\) or \(k>n/2-\sqrt n\), and
\(\alpha\) ranges over all integers in \(\{0,\ldots,2^{n/2}-1\}\) for
\(\sqrt n\le k\le n/2-\sqrt n\).
\end{lemma}

Each solution in $\{0,1\}^n$ is Pareto optimal, and its Pareto front has a size of $
(\left\lfloor n'-\sqrt n\right\rfloor
-\left\lceil\sqrt n\right\rceil+1)
(2^{n'}-1)+n'+1
$. The following result gives an equivalent condition for reaching an additive \(\varepsilon\)-approximation.

\begin{lemma}[\cite{HorobaN09}]
\label{lem:approx-condition}
A set \(P\) reaches an additive \(\varepsilon\)-approximation
if and only if, for each \(j\in[0..n']\), there exists a solution
\(x\in P\) such that \(|x'|_1=j\).
\end{lemma}

\subsection{The MOEA/D Algorithm}
\label{subsec:moead}
The \MOD, proposed by~Zhang and Li~\cite{ZhangL07}, decomposes a multi-objective problem into $H+1$ single-objective subproblems and solves them co-evolutionarily (for some $H\in\N_+$).
The \(i\)-th subproblem ($i \in [0..H]$) is associated with a weight \(\lambda_i=\frac{i}{H}\). For our pseudo-Boolean bi-objective maximization problem, the $i$-th subproblem (denoted by WS in Algorithm~\ref{alg:moead}) for the canonical weighted-sum decomposition is to maximize
\begin{equation*}
g_{\lambda_i}(x)=\lambda_i f_1(x)+(1-\lambda_i) f_2(x),
\label{eq:weight-sum-scalar-function}
\end{equation*}
among $x\in\{0,1\}^n$.

For another canonical Tchebycheff decomposition (denoted by TCH in Algorithm~\ref{alg:moead}), the $i$-th subproblem is to minimize
\begin{equation*}
h_{\lambda_i}(x\mid z^*) =\max\Bigl\{ \lambda_i \left(z_1^*-f_1(x)\right),(1-\lambda_i)\left(z_2^*-f_2(x)\right) \Bigr\},
\label{eq:Tchebycheff-scalar-function}
\end{equation*}
where \(z^* = (z_1^*, z_2^*)\) is the reference point and \(z_j^*\) \((j = 1,2)\) records the best \(j\)-th objective value among all solutions evaluated so far.

After the decomposition, the \MOD solves the subproblems co-evolutionarily. Following the common setting in the evolutionary theory community (e.g.,~\cite{LiZZZ16}), we set the
neighborhood size to \(1\). Each subproblem is initialized with a random solution. In each iteration, for the $i$-th subproblem, an offspring $y$ is generated from its current solution $x_i$. As common in the \MOD theory~\cite{LiZZZ16} and the theory of other MOEAs~\cite{ZhengLD22,ZhengD23aij,WiethegerD23,OprisDNS24,BianZLQ25,RenBLQ24}, this first work for the approximation theory of the \MOD only considers the standard bitwise mutation as the variation operator, and the effect of other variation operators is an interesting future work. Only for the Tchebycheff decomposition, $z^*$ is updated w.r.t. $f(y)$ before the survival selection. For the survival selection, if $y$ has better (or equal) subproblem fitness than $x_i$, the replacement happens. No matter whether $y$ is better or not, $y$ will be considered in the update of the external archive $P$, which stores the nondominated solutions among all solutions generated so far.

\begin{algorithm}[!htbp]
\small
\caption{The MOEA/D maximizing a bi-objective problem
$f:\{0,1\}^n\to\mathbb{R}^2$}
\label{alg:moead}
\renewcommand{\algorithmicrequire}{\textbf{Input:}}
\renewcommand{\algorithmicensure}{\textbf{Output:}}
\begin{algorithmic}[1]
\REQUIRE Objective function
$f=(f_1,f_2):\{0,1\}^n\to\mathbb{R}^2$;
weight parameters $\lambda_0,\lambda_1,\ldots,\lambda_H$;
decomposition method $\mathcal D\in\{\mathrm{WS},\mathrm{TCH}\}$;
mutation operator $\operatorname{mut}$; stopping criterion.
\ENSURE External nondominated archive $P$.
\STATE Initialize $P\gets\emptyset$.
\label{line:init-archive}
\STATE For each subproblem $i\in\{0,1,\ldots,H\}$, generate an initial
solution $x_i\in\{0,1\}^n$ uniformly at random and evaluate $f(x_i)$.
\label{line:init-solutions}
\IF{$\mathcal D=\mathrm{TCH}$}
    \STATE Set
    $z_1^*\gets \max_{i\in\{0,1,\ldots,H\}} f_1(x_i)$
    and
    $z_2^*\gets \max_{i\in\{0,1,\ldots,H\}} f_2(x_i)$.
    \label{line:init-ideal-point}
\ENDIF
\FOR{$i=0,1,\ldots,H$}
    \IF{there is no $x\in P$ such that $f(x)\succ f(x_i)$}
        \STATE
        $\begin{aligned}[t]
        P\gets{}&
        \left(P\setminus\{x\in P\mid f(x_i)\succeq f(x)\}\right)\\
        &{}\cup\{x_i\}.
        \end{aligned}$
    \ENDIF
\ENDFOR
\label{line:update-initial-archive}
\WHILE{the stopping criterion is not met}
\label{line:while}
    \FOR{each subproblem $i=0,1,\ldots,H$}
    \label{line:for-subproblem}
        \STATE Generate an offspring
        $y\gets\operatorname{mut}(x_i)$ and evaluate $f(y)$.
        \label{line:mutation}
        \IF{$\mathcal D=\mathrm{TCH}$}
            \STATE Update the ideal point by setting
            $z_1^*\gets\max\{z_1^*,f_1(y)\}$ and
            $z_2^*\gets\max\{z_2^*,f_2(y)\}$.
            \label{line:update-ideal-point}
            \IF{$h_{\lambda_i}(y\mid z^*)
            \le h_{\lambda_i}(x_i\mid z^*)$}
                \STATE $x_i\gets y$.
                \label{line:tch-acceptance-update}
            \ENDIF
        \ELSIF{$\mathcal D=\mathrm{WS}$}
            \IF{$g_{\lambda_i}(y)\ge g_{\lambda_i}(x_i)$}
                \STATE $x_i\gets y$.
                \label{line:ws-acceptance-update}
            \ENDIF
        \ENDIF
        \label{line:acceptance-condition}
        \IF{there is no $x\in P$ such that $f(x)\succ f(y)$}
            \STATE
            $\begin{aligned}[t]
            P\gets{}&
            \left(P\setminus\{x\in P\mid f(y)\succeq f(x)\}\right)\\
            &{}\cup\{y\}.
            \end{aligned}$
            \label{line:update-archive}
        \ENDIF
    \ENDFOR
    \label{line:end-for}
\ENDWHILE
\STATE \textbf{return} $P$.
\label{line:return}
\end{algorithmic}
\end{algorithm}

As in the theory community, we do not set a termination criterion, but to analyze the first time when the algorithm reaches our goal. Specifically, for this work, we consider the first time when $P$ reaches an additive \(\varepsilon\)-approximation of the Pareto front for the \LF$'_\eps$ problem. %
In this work, the \emph{runtime} is the number of function evaluations required to obtain an additive \(\varepsilon\)-approximation. Noting that each iteration conducts \(H+1\) function evaluations, we know that such a runtime is also the product of $H+1$ and the number of iterations to witness such an approximation for the first time.

Here, we show a simple preservation property of \(P\), which will be used in our runtime analyses in later sections. Specifically, the following lemma shows that once \(P\) contains a solution with $j$ ones in the first half (for some $j\in[1..n']$), $P$ will contain at least one solution with $j$ ones in its first half in all future iterations. 
\begin{lemma}
\label{lem:external-non-archive}
Consider Step~\ref{line:update-archive} of Algorithm~\ref{alg:moead}. If at some iteration \(P\) contains a solution \(x\) with \(|x'|_1=j, j\in[0..n']\), then in every future generation \(P\) contains at least one solution \(y\) with \(|y'|_1=j\).
\end{lemma}

\begin{proof}
    Let \(y\) be a solution that is newly used to update \(P\).
    If \(|y'|_1 <j\), we have
    \(LF'_{\varepsilon,1}(y)=\left(2|y'|_1+2^{-n/2}\BV\left(y''\right)\right)\varepsilon\le \left(2(j-1)+1\right)\varepsilon < \left(2j+2^{-n/2}\BV\left(x''\right)\right)\varepsilon = LF'_{\varepsilon,1}(x)\). Hence, \(y \not\succeq x\) and $x$ will not be removed.
    If \(|y'|_1 >j\), we have
    \(LF'_{\varepsilon,2}(y)=\left(2|y'|_0+2^{-n/2}BV\left(\overline{y''}\right)\right)\varepsilon\le \left(2(\frac 12n-j-1)+1\right)\varepsilon < \left(2(\frac 12n-j)+2^{-n/2}\BV\left(\overline{x''}\right)\right)\varepsilon = LF'_{\varepsilon,2}(x)\). Hence, \(y \not\succeq x\) and $x$ will not be removed.
    Hence, \(y\) that removes \(x\) from \(P\) must have \(|y'|_1=j\). Thus, this lemma is proved.
\end{proof}

\FloatBarrier
\subsection{Runtime Results of the MOEA/D}
\label{ssec:existing-moead-runtime}
Now we give an overall literature review of the runtime analyses of the \MOD. Li et al.~\cite{LiZZZ16} conducted the first runtime analysis of the \MOD. In their work, the neighborhood size is set to $1$. By setting the subproblem size $H+1$ equal to the Pareto front size, the function value set of the optima among all subproblems provides full coverage of the Pareto front. Specifically, they proved the expected runtime of $O(n^2\log n)$ and $O(n^3)$ for the \MOD with original Tchebycheff decomposition to cover the full Pareto front of \cocz and \lptno benchmarks, respectively. Besides, for the idealized seri-\MOD, a variant of the \MOD, they obtained matching upper and lower expected runtime bounds of $\Theta(n\log n)$ on \cocz and $\Theta(n^2)$ on \lptno. Following these two settings, the expected runtime $O(\max\{k,1\}n\log n)$ of the \MOD with Tchebycheff decomposition on the \OMM variant with conflict degree of $k$ is then obtained~\cite{Zheng26}.

Subsequent research explored the scenario where $H+1$ differs from the Pareto front size. Maintaining the neighborhood size of $1$ but with $H=O(1)$, upper bounds of the runtime were obtained for the \MOD using Tchebycheff decomposition, equipped with the crossover, somatic contiguous hypermutation, or fast somatic contiguous hypermutation, to cover the Pareto front of the \cocz and \lptno benchmarks~\cite{HuangZCH19,HuangZ20,CorusOY25}. Doerr, Krejca, and Weeks~\cite{DoerrKW24} further generalized the subproblem size $H+1$ to a broader setting ($H\in[1..n]$). They proved expected runtime upper bounds of $O(nH\log n+n^{n/(2H)}H\log n)$ and $O(nH\log n+n^\beta\log n)$ for standard bitwise mutation and power-law mutation with exponent $\beta\in(1,2)$, respectively, on \omm. For standard bitwise mutation, they additionally proved an $\Omega(n^{1/2(n/H+1)}\sqrt{H}\,2^{-n/H})$ bound for the second phase, that is, the process starting after all subproblem optima have been found and ending when the remaining Pareto-front points are generated. This lower bound is not tight for the second phase and also not tight for the runtime.
Recently, also considering a general setting for $H=\Omega(\log n)\cap O(n^a)$ for any constant $a>0$, Zhang et al.~\cite{ZhangZZD26} provided the first complete runtime analysis of the \MOD with the original weighted-sum decomposition, proving expected bounds of $O(Hn\log n)$ on \OMM and $O(Hn\log n+n^k)$ on \ojzj for full Pareto-front coverage. For the Tchebycheff decomposition on \ojzj, they obtained expected runtime bounds of $O(Hn^k)$ for $H\ge n$ and $O(H\max\{n^{n/H}\ln(n/H),n^k\})$ for \(H<n\).

There are two other literatures related to the theoretical aspects of the \MOD. Huang et al.~\cite{HuangZLL21} demonstrated the theoretical results for each subproblem to reach its respective optimum; however, they did not provide runtime results for the full coverage of, or a good approximation to, the Pareto front. Instead of the standard weighted-sum decomposition, Do et al.~\cite{DoNNS23} considered a problem-specific one tailored to the geometry of the convex hull of the non-dominated front, targeting the Pareto front approximation for multi-objective minimum weight base problems. They proved that this \MOD variant finds all extreme points in expected fixed-parameter polynomial time, yielding a factor-$2$ approximation in the bi-objective case and a factor-$k$ approximation for $k$ objectives.

In summary, to date, there are no mathematical analyses regarding how the standard \MOD approximates the Pareto front (noting that the analysis in~\cite{DoNNS23} applies only to a tailored variant). Besides, there is no tight runtime bound for the standard \MOD (noting that the tight bounds in~\cite{LiZZZ16} apply only to the idealized seri-\MOD).

\section{\texorpdfstring{\(O(n\log^2 n)\) Runtime for the Weighted-Sum Decomposition}{O(n log squared n) Runtime for the Weighted-Sum Decomposition}}
\label{sec:weighted-sum}
Recall that no approximation analysis exists for the standard \MOD discussed in the previous section. Although the Pareto front coverage theory of the \MOD (where the subproblem size $H+1$ is less than the Pareto front) might be interpreted as an approximation theory, these results are confined to simple benchmarks such as \cocz and \omm. In these benchmarks, the Pareto front size is relatively small, and popular MOEAs only exhibit the same asymptotic runtime as the simple toy algorithms, like GSEMOs~\cite{LaumannsTZ04}.

To gain a systematic understanding of how the \MOD approximates the Pareto front, from this section on, we will present the theoretical results for the \MOD with two canonical decomposition methods on the \LF$_\eps'$ benchmark. This benchmark features a Pareto front of larger size, which is more practical (e.g., the size is infinite for a continuous segment), and it is also where the popular MOEAs demonstrate their superiority over the toy algorithm~\cite{LiZZD25}. In this section, we start with the MOEA/D using the weighted-sum decomposition, and establish an expected runtime of $O(n \log^2 n)$ for achieving an additive \(\varepsilon\)-approximation.

\subsection{Optimal Solution Sets of the Subproblems}
Recalling the weighted-sum decomposition described in Section~\ref{subsec:moead}, we present the following theorem, which gives the explicit formulation of the subproblems.
\begin{theorem}
\label{theo:weighted-sum}
Let \(n\ge20\). Consider using the MOEA/D with weighted-sum decomposition to maximize \(\LF'_{\varepsilon}\). Then the \(i\)-th subproblem (with weight \(\lambda = i/H,i\in [0..H]\)) is to maximize
\[
g_\lambda(x)
=
\begin{cases}
\left((1-\lambda)n+(4\lambda-2)|x'|_1\right)\varepsilon,
& |x'|_1\notin \left[\lceil\sqrt n\rceil..\lfloor n/2-\sqrt n \rfloor\right],\\[1mm]
\begin{aligned}
\big(& (1-\lambda)n+(4\lambda-2)|x'|_1 \\
& +(1-\lambda)\left(1-2^{-n/2}\right)\\
&+(2\lambda-1)2^{-n/2}\BV(x'') \big)\varepsilon,
\end{aligned}
& \text{otherwise}.
\end{cases}
\]
for \(x = x' x'' \in \{0, 1\}^{n}\), where \(x', x'' \in \{0,1\}^{n/2}\).
\end{theorem}

\begin{proof}
Since \(n\ge 20\), we have \(\lceil\sqrt n\rceil \ge \sqrt n\) and \(\lfloor n/2-\sqrt n \rfloor \le n/2-\sqrt n\). If \(|x'|_1\notin \left[\lceil\sqrt n\rceil..\lfloor n/2-\sqrt n \rfloor\right]\), we easily know that
\[\begin{aligned}
    \min\{|x'|_1, |x'|_0\}&\le \max \left\{\lceil\sqrt n\rceil-1, \tfrac 12 n-\left(\lfloor \tfrac 12 n-\sqrt n \rfloor+1\right)\right\}\\
    &= \lceil\sqrt n\rceil-1 < \sqrt n.
\end{aligned}
\]
Then recalling the definition of \(\LF_\varepsilon'\),
\[
\begin{aligned}
g_\lambda(x)
&=
\lambda \LF'_{\varepsilon,1}(x)
+
(1-\lambda)\LF'_{\varepsilon,2}(x)\\
&=
\lambda \cdot 2|x'|_1\cdot\varepsilon
+
(1-\lambda)\cdot 2|x'|_0\cdot \varepsilon\\
&=
\lambda \cdot 2|x'|_1\cdot\varepsilon
+
(1-\lambda)\cdot 2\left(\tfrac 12 n - |x'|_1\right)\cdot \varepsilon\\
&= \left((1-\lambda)n+(4\lambda - 2)|x'|_1\right)\varepsilon.
\end{aligned}
\]
If \(|x'|_1\in \left[\lceil\sqrt n\rceil..\lfloor n/2-\sqrt n \rfloor\right]\), then
\[\begin{aligned}
    \min\{|x'|_1, |x'|_0\}&\ge \min \left\{\lceil\sqrt n\rceil, \tfrac12 n-\lfloor \tfrac 12 n-\sqrt n \rfloor\right\}\\
    &\ge \min\left\{\sqrt n, \tfrac{1}{2}n - \left(\tfrac{1}{2}n-\sqrt n\right)\right\} = \sqrt n.
\end{aligned}
\]
Hence,
\begin{equation*}
\begin{split}
g_\lambda(x)
&=
\lambda \LF'_{\varepsilon,1}(x)
+
(1-\lambda)\LF'_{\varepsilon,2}(x)\\
&=
\lambda\left(2|x'|_1+2^{-n/2}\BV({x''})\right)\varepsilon
+
(1-\lambda)\left(2|x'|_0+2^{-n/2}\BV({\overline {x''}})\right)\varepsilon\\
&= \lambda\left(2|x'|_1+2^{-n/2}\BV({x''})\right)\varepsilon
+
(1-\lambda)\Bigl(2\left(\tfrac12 n-|x'|_1\right)\\
&\quad+2^{-n/2}\left(2^{n/2}-1-\BV({ {x''}})\right)\Bigr)\varepsilon\\
&=\Bigl(\left(2\lambda - 2(1-\lambda)\right)|x'|_1
+
\left(\lambda 2^{-n/2}-(1-\lambda)2^{-n/2}\right)\BV\left(x''\right)\\
&\quad+(1-\lambda)n+(1-\lambda)2^{-n/2}\left(2^{n/2}-1\right)\Bigr)\varepsilon\\
&=\Bigl(
(1-\lambda)n
+(4\lambda-2)|x'|_1
+(1-\lambda)\left(1-2^{-n/2}\right)\\
&\quad+(2\lambda-1)2^{-n/2}\BV({x''})
\Bigr)\varepsilon. \qedhere
\end{split}
\end{equation*}
\end{proof}

For ease of presentation, unless otherwise stated, in the following, $z'$ and $z''$ refer to the first half and the second half of some bitstring $z$, i.e., $z'=z_{[1..n/2]}$ and $z''=z_{[n/2+1..n]}$.

To prove Theorem~\ref{theo:ws-global-values}, we first give the following two lemmas, which collect the intermediate results that will be used to determine its global maximum and the corresponding set of maximizers.
\begin{lemma}
\label{lem:reg-max}
Let \(n\ge20\),
\(
B
=
\left\{
x\mid|x'|_1\notin
\left[\lceil\sqrt n\rceil..\lfloor n/2-\sqrt n\rfloor\right]\right\},
\)
and
\(
\overline{B}
=
\{0,1\}^n\setminus B.
\)
Let \(g_\lambda(\cdot)\) be defined as in
Theorem~\ref{theo:weighted-sum} for \(\lambda\in[0,1]\). Then
\[
\max_{x\in B} g_\lambda(x)
=
\begin{cases}
(1-\lambda)n\varepsilon, & \lambda<\frac12,\\[1mm]
\tfrac 12 n\varepsilon, & \lambda=\frac12,\\[1mm]
\lambda n\varepsilon, & \lambda>\frac12,
\end{cases}
\]
and
\[
\arg\max_{x\in B}
g_\lambda(x)
=
\begin{cases}
\{x\mid x'=0^{n/2},\ x''\in\{0,1\}^{n/2}\},
& \lambda<\frac12,\\[1mm]
B,
& \lambda=\frac12,\\[1mm]
\{x\mid x'=1^{n/2},\ x''\in\{0,1\}^{n/2}\},
& \lambda>\frac12.
\end{cases}
\]
Besides,
\[
\max_{x\in\overline{B}}
g_\lambda(x)
=
\begin{cases}
\left(
(1-\lambda)n
+(4\lambda-2)\lceil\sqrt n\rceil
+(1-\lambda)(1-2^{-n/2})
\right)\varepsilon,
& \lambda<\frac12,
\\[2mm]
\left(
\frac 12 n+\frac12(1-2^{-n/2})
\right)\varepsilon,
& \lambda=\frac12,
\\[2mm]
\left(
(1-\lambda)n
+(4\lambda-2)\lfloor n/2-\sqrt n\rfloor
+\lambda(1-2^{-n/2})
\right)\varepsilon,
& \lambda>\frac12,
\end{cases}
\]
and
\[
\arg\max_{x\in\overline{B}}
g_\lambda(x)
=
\begin{cases}
\{x\mid |x'|_1=\lceil\sqrt n\rceil,\ x''=0^{n/2}\},
& \lambda<\frac12,
\\[2mm]
\overline{B},
& \lambda=\frac12,
\\[2mm]
\{x\mid |x'|_1=\lfloor n/2-\sqrt n\rfloor,\ x''=1^{n/2}\},
& \lambda>\frac12.
\end{cases}
\]
\end{lemma}

\begin{proof}
In the following, we first consider the case when \(x\in B\). From Theorem~\ref{theo:weighted-sum}, we have
\[
    {g_\lambda(x)}=\left((1-\lambda)n+(4\lambda-2)|x'|_1\right){\varepsilon}.
\]
If \(\lambda<1/2\), then \(4\lambda-2<0\), and the maximum is attained only when \(|x'|_1 = 0\). Thus, \( \max_{x \in B}g_\lambda(x)=(1-\lambda)n\varepsilon\). If \(\lambda=1/2\), then \(4\lambda-2=0\). Hence \(\max_{x\in B}g_\lambda(x)=\tfrac{1}{2}n\varepsilon\), which is reached at any \(x\in B\). If \(\lambda>1/2\), then \(4\lambda-2>0\), and the maximum is attained only when \(|x'|_1 = n/2\). Thus, \(\max_{x\in B}g_\lambda(x)= \left((1-\lambda)n + (4\lambda-2)\tfrac{1}{2}n\right)\varepsilon= \lambda n\varepsilon \).

Now we consider the case when \(x\in \overline {B}\), that is, when \(x\) has its \(|x'|_1\in \left[\lceil\sqrt n\rceil..\lfloor n/2-\sqrt n\rfloor\right]\). From Theorem~\ref{theo:weighted-sum}, we have
\[\begin{aligned}
     {g_\lambda(x)}&=\Bigl((1-\lambda)n+(4\lambda-2)|x'|_1+(1-\lambda)(1-2^{-n/2})\\
    &\quad+(2\lambda-1)2^{-n/2}\BV\left(x''\right)\Bigr){\varepsilon}.
\end{aligned}
\]
If \(\lambda < 1/2\), then \(4\lambda-2 < 0\) and \((2\lambda-1)2^{-n/2} < 0\). Hence the maximum is attained only when
\(|x'|_1 = \lceil\sqrt n \rceil\) and \(\BV(x'') = 0\), that is, only when \(|x'|_1 = \lceil\sqrt n \rceil\) and \(x'' = 0^{n/2}\).
Then \[\max_{x\in\overline{B}}g_\lambda(x) = \left(
(1-\lambda)n
+(4\lambda-2)\lceil\sqrt n\rceil
+(1-\lambda)(1-2^{-n/2})
\right)\varepsilon.\]
If \(\lambda = 1/2\), then \(4\lambda-2 = (2\lambda-1)2^{-n/2} = 0\) and \(g_{\lambda}(x) = \left(
\tfrac 12 n+\tfrac12(1-2^{-n/2})\right)\varepsilon\). Then \[
\max_{x\in\overline{B}}g_\lambda(x) = \left(\tfrac 12 n+\tfrac12(1-2^{-n/2})\right)\varepsilon
,\] which is attained at any \(x\in {\overline B}\).
If \(\lambda > 1/2\), then \(4\lambda-2 > 0\) and \((2\lambda-1)2^{-n/2} > 0\). Hence the maximum is attained only when
\(|x'|_1 = \lfloor n/2 - \sqrt n \rfloor\) and \(\BV(x'') = 2^{n/2}-1\). Then \begin{equation*}
\max_{x\in\overline{B}}g_\lambda(x) =
\left(
(1-\lambda)n+(4\lambda-2)\left\lfloor \tfrac12n-\sqrt n\right\rfloor+\lambda(1-2^{-n/2})\right)\varepsilon. \qedhere
\end{equation*}
\end{proof}

\begin{lemma}
\label{lem:boundary-dominance}
Let \(n\ge20\), let \(B\) and \(\overline{B}\) be defined as in Lemma~\ref{lem:reg-max}, and let \(g_\lambda(\cdot)\) be defined as in Theorem~\ref{theo:weighted-sum} for \(\lambda\in [0,1]\). Let \(\Delta _\lambda^L= \left(2-4\lambda\right)\lceil\sqrt n\rceil-(1-\lambda)\left(1-2^{-n/2}\right)\) and \(\Delta _\lambda^R= \left(4\lambda-2\right)\left(\frac12n-\lfloor \frac 12 n - \sqrt n\rfloor\right)-\lambda\left(1-2^{-n/2}\right)\). Then the following statements hold.
\begin{itemize}
\item \(\max_{x\in B} g_\lambda(x)>\max_{x\in\overline{B}} g_\lambda(x)\) iff \((\lambda<\frac12,\Delta_\lambda^L>0)\) or \((\lambda>\frac12,\Delta_\lambda^R>0)\).

\item \(\max_{x\in B} g_\lambda(x)=\max_{x\in\overline{B}} g_\lambda(x)\) iff \((\lambda<\frac12,\Delta_\lambda^L=0)\) or \((\lambda>\frac12,\Delta_\lambda^R=0)\).

\item \(\max_{x\in B} g_\lambda(x)<\max_{x\in\overline{B}} g_\lambda(x)\) iff \((\lambda<\frac12,\Delta_\lambda^L<0)\), \(\lambda=\frac12\), or \((\lambda>\frac12,\Delta_\lambda^R<0)\).
\end{itemize}
\end{lemma}

\begin{proof}
If \(\lambda<1/2\), from Lemma~\ref{lem:reg-max}, we have
\[
\begin{aligned}
&\max_{x\in B} g_\lambda(x)
-\max_{x\in\overline{B}} g_\lambda(x)\\
&=
(1-\lambda)n\varepsilon
-
\left((1-\lambda)n+(4\lambda-2)\lceil\sqrt n\rceil
+(1-\lambda)\left(1-2^{-n/2}\right)\right)\varepsilon\\
&=
\left(
-(4\lambda-2)\lceil\sqrt n\rceil
-(1-\lambda)\left(1-2^{-n/2}\right)
\right)\varepsilon=
\Delta_\lambda^L\varepsilon.
\end{aligned}
\]
Hence, if \(\Delta_{\lambda}^L>0\),
\(\max_{x\in B} g_\lambda(x)>\max_{x\in\overline{B}} g_\lambda(x)\).
If \(\Delta_{\lambda}^L<0\),
\(\max_{x\in B} g_\lambda(x)<\max_{x\in\overline{B}} g_\lambda(x)\).
If \(\Delta_{\lambda}^L=0\),
\(\max_{x\in B} g_\lambda(x)=\max_{x\in\overline{B}} g_\lambda(x)\).
Then the cases related to \(\lambda<1/2\) are proved.

If \(\lambda=1/2\), from Lemma~\ref{lem:reg-max}, we have
\[
\begin{aligned}
&\max_{x\in B} g_\lambda(x)
-\max_{x\in\overline{B}} g_\lambda(x) \\
&=
\tfrac12 n\varepsilon
-
\left(\tfrac12 n+\tfrac12\left(1-2^{-n/2}\right)\right)\varepsilon=
-\tfrac12\left(1-2^{-n/2}\right)\varepsilon
<0.
\end{aligned}
\]
Then the case related to \(\lambda=1/2\) is proved.

If \(\lambda>1/2\), from Lemma~\ref{lem:reg-max}, we have
\[
\begin{aligned}
&\max_{x\in B} g_\lambda(x)
-\max_{x\in\overline{B}} g_\lambda(x)\\
&=
\lambda n\varepsilon
-
\left((1-\lambda)n
+(4\lambda-2)\lfloor \tfrac 12 n-\sqrt n\rfloor
+\lambda\left(1-2^{-n/2}\right)\right)\varepsilon\\
&=
\left(
(2\lambda-1)n
-(4\lambda-2)\lfloor \tfrac 12 n-\sqrt n\rfloor
-\lambda\left(1-2^{-n/2}\right)
\right)\varepsilon=\Delta_\lambda^R\varepsilon.
\end{aligned}
\]
Hence, if \(\Delta_{\lambda}^R>0\),
\(\max_{x\in B} g_\lambda(x)>\max_{x\in\overline{B}} g_\lambda(x)\).
If \(\Delta_{\lambda}^R<0\),
\(\max_{x\in B} g_\lambda(x)<\max_{x\in\overline{B}} g_\lambda(x)\).
If \(\Delta_{\lambda}^R=0\),
\(\max_{x\in B} g_\lambda(x)=\max_{x\in\overline{B}} g_\lambda(x)\).
Then the cases related to \(\lambda>1/2\) are proved.
\end{proof}

Combine Lemmas~\ref{lem:reg-max} and~\ref{lem:boundary-dominance}, we obtain the following theorem, which characterizes the optimal solution set of each subproblem.

\begin{theorem}
\label{theo:ws-global-values}
Let \(n\ge20\). Consider using the MOEA/D with the weighted-sum decomposition to maximize \(\LF'_\varepsilon\). %
Let \(\Delta _\lambda^L= \left(2-4\lambda\right)\lceil\sqrt n\rceil-(1-\lambda)\left(1-2^{-n/2}\right)\) and \(\Delta _\lambda^R= \left(4\lambda-2\right)\left(\frac12n-\lfloor \frac 12 n - \sqrt n\rfloor\right)-\lambda\left(1-2^{-n/2}\right)\) for \(\lambda=\lambda_i := i/H, i\in[0..H]\). Then the optimal set of the \(i\)-th subproblem \((i\in[0..H])\) is
\[
S_i=
\begin{cases}
\{x\mid x'=0^{n/2}\},
& i<\tfrac 12H,\ \Delta_{\lambda_i}^L>0,\\[1mm]
\left\{x\mid x'=0^{n/2}\ \text{or}\ \left(|x'|_1=\lceil\sqrt n\rceil,\ x''=0^{n/2}\right)\right\},
& i<\tfrac 12H,\ \Delta_{\lambda_i}^L=0,\\[1mm]
\{x\mid |x'|_1=\lceil\sqrt n\rceil,\ x''=0^{n/2}\},
& i<\tfrac 12H,\ \Delta_{\lambda_i}^L<0,\\[1mm]
\{x\mid \lceil\sqrt n\rceil\le |x'|_1\le \lfloor n/2-\sqrt n\rfloor\},
& H \text{ is even and } i=\tfrac 12H,\\[1mm]
\{x\mid |x'|_1=\lfloor n/2-\sqrt n\rfloor,\ x''=1^{n/2}\},
& i>\tfrac 12H,\ \Delta_{\lambda_i}^R<0,\\[1mm]
\left\{x\mid \left(|x'|_1=\lfloor n/2-\sqrt n\rfloor,\ x''=1^{n/2}\right)\ \text{or}
\ x'=1^{n/2}\right\},
& i>\tfrac 12H,\ \Delta_{\lambda_i}^R=0,\\[1mm]
\{x\mid x'=1^{n/2}\},
& i>\tfrac 12H,\ \Delta_{\lambda_i}^R>0.
\end{cases}
\]
\end{theorem}

\begin{proof}
Since \(\lambda_i < 1/2\) if and only if \(i < H/2\), \(\lambda_i > 1/2\) if and only if \(i > H/2\), and \(\lambda_i = 1/2\) if and only if \(i = H/2\), the claimed optimal solution sets follow directly from Lemmas~\ref{lem:reg-max} and ~\ref{lem:boundary-dominance}.
\end{proof}
Although the optimal solution set in Theorem~\ref{theo:ws-global-values} has a complex form, for some subproblems, the optimal solutions admit a single unified form.

\begin{corollary}
\label{cor:biased-subproblem-optimal-sets}
Let \(n \ge 20\). Consider using the MOEA/D with the weighted-sum decomposition to maximize \(\LF'_\varepsilon\). Let \(S_i\) be the optimal solution set of the \(i\)-th \((i\in[0..H])\) subproblem. We have following results.
\begin{enumerate}
\item If \(i \le \tfrac 13H\), then \(S_i = \{x\mid x'=0^{n/2}\}\).
\item If \(i \ge \tfrac23H\), then \(S_i = \{x\mid x'=1^{n/2}\}\).
\end{enumerate}
\end{corollary}

\begin{proof}Recall \(\Delta_{\lambda_i}^L\) and \(\Delta_{\lambda_i}^R\) defined in Lemma~\ref{lem:boundary-dominance}. Note that if \(i\le H/3\), we have \(\lambda_i\le 1/3\), and thus
\[
\begin{aligned}
\Delta_{\lambda_i}^L
&=
4\left(\tfrac12-\lambda_i\right)\lceil\sqrt n\rceil
-
(1-\lambda_i)(1-2^{-n/2}) \\
&\ge
\tfrac{2}{3}\lceil\sqrt n\rceil
-
(1-\lambda_i)(1-2^{-n/2}) >
1-(1-\lambda_i)(1-2^{-n/2}) >0,
\end{aligned}
\]
where the second inequality uses \(\lceil \sqrt n\rceil \ge 4 > \tfrac 32 \) for \(n\ge20\).
We also note that if \(i\ge2H/3\), we have \(\lambda_i\ge2/3\) and
\[
\begin{aligned}
\Delta_{\lambda_i}^R
&=
4\left(\lambda_i-\tfrac12\right)
\left(\tfrac 12 n-\lfloor \tfrac 12 n-\sqrt n\rfloor\right)
-
\lambda_i(1-2^{-n/2}) \\
&\ge
\tfrac{2}{3}
\left(\tfrac 12 n-\lfloor \tfrac12 n-\sqrt n\rfloor\right)
-
\lambda_i(1-2^{-n/2}) >
1-\lambda_i(1-2^{-n/2})>0,
\end{aligned}
\]
where the second inequality uses \(\tfrac 12 n-\lfloor \tfrac 12 n-\sqrt n\rfloor \ge \sqrt n\ge 4 > \tfrac 32 \) for \(n\ge 20\).
Therefore, from Theorem~\ref{theo:ws-global-values}, we obtain this corollary.
\end{proof}

Now we show that, for the subproblems in Corollary~\ref{cor:biased-subproblem-optimal-sets}, the function exhibits a \emph{monotone trend} with respect to $|x'|_1$, see Lemma~\ref{lem:acc-one-layer-prog}. Note here that when $|x'|_1=|y'|_1$, the comparison of $g_{\lambda_i}(x)$ and $g_{\lambda_i}(y)$ is not necessarily determined. As will become clear later, this indeterminacy does not affect our subsequent analysis.

\begin{lemma}
\label{lem:acc-one-layer-prog}
Let \(i\in[0..H]\), and let \(g_{\lambda_i}, \lambda_i = i/H\) be defined as in Theorem~\ref{theo:weighted-sum} for the \(i\)-th subproblem. Then for any two solutions \(x,y\in\{0,1\}^n\), the following results hold.
\begin{enumerate}
    \item If \(i \le H/3\) and  \(|y'|_1<|x'|_1\), then \(g_{\lambda_i}(x) < g_{\lambda_i}(y)\).

    \item If \(i\ge 2H/3\) and \(|y'|_1>|x'|_1\), then \(g_{\lambda_i}(x) < g_{\lambda_i}(y)\).
\end{enumerate}
\end{lemma}

\begin{proof}
For any solution \(z\in \{0,1\}^n\), we rewrite
\[
g_{\lambda_i}(z)
=\left((1-\lambda_i)n+(4\lambda_i-2)|z'|_1+B_i(z)\right)\varepsilon,
\]
where \(B_i(z)=0\) if \(|z'|_1\notin \left[\lceil\sqrt n\rceil..\lfloor n/2-\sqrt n\rfloor\right]\), and \(B_i(z)=(1-\lambda_i)(1-2^{-n/2})+(2\lambda_i-1)2^{-n/2}\BV(z'')\) if \(|z'|_1\in\left[\lceil\sqrt n\rceil..\lfloor n/2-\sqrt n\rfloor\right]\). Then
\begin{equation}
g_{\lambda_i}(y)-g_{\lambda_i}(x)=\left((4\lambda_i-2)(|y'|_1-|x'|_1)+B_i(y)-B_i(x)\right)\varepsilon.
\label{eq:acc-equation}
\end{equation}

If \(i \le H/3\), then \(\lambda_i\le1/3\) and hence \(2\lambda_i-1<0\). Also noting that \[
\begin{aligned}
    &(1-\lambda_i)\left(1-2^{-n/2}\right)+(2\lambda_i-1)2^{-n/2}\left(2^{n/2}-1\right)\\
    &=(1-\lambda_i+2\lambda_i-1)\left(1-2^{-n/2}\right)
    = \lambda_i\left(1-2^{-n/2}\right)\ge 0
\end{aligned}
\]
as \(\lambda_i \ge 0\), we have \(0\le B_i(z) \le (1-\lambda_i)(1-2^{-n/2})\) holds for any \(z\in\{0,1\}^n\). Then
\begin{equation}
    -(1-\lambda_i)(1-2^{-n/2})\le B_i(y)-B_i(x)\le (1-\lambda_i)(1-2^{-n/2}).
\label{eq:tail-item-bound}
\end{equation}
If \(|y'|_1<|x'|_1\), then \(|x'|_1-|y'|_1\ge1\). With \eqref{eq:acc-equation}, \eqref{eq:tail-item-bound} and \(4\lambda_i-2<0\) for \(i \le H/3\), we have
\begin{equation}
    \begin{aligned}
g_{\lambda_i}(y)-g_{\lambda_i}(x)
&\ge \left(2-4\lambda_i-(1-\lambda_i)\left(1-2^{-n/2}\right)\right)\varepsilon\\
&=\left(1-3\lambda_i+(1-\lambda_i)2^{-n/2}\right)\varepsilon > 0.
\label{eq:left-replace}
\end{aligned}
\end{equation}
Then the first statement is proved.

Analogously, if \(i\ge 2H/3\), then \(\lambda_i \ge2/3\), \(2\lambda_i -1 >0\), \(0\le B_i(z) \le\lambda_i(1-2^{-n/2})\) holds for any \(z\in \{0,1\}^n\), and
\[
-\lambda_i(1-2^{-n/2})\le B_i(y)-B_i(x)\le \lambda_i(1-2^{-n/2}).
\] If \(|y'|_1>|x'|_1\), then
\begin{equation}
\begin{split}
    g_{\lambda_i}(y)-g_{\lambda_i}(x)&\ge
\left(4\lambda_i-2-\lambda_i\left(1-2^{-n/2}\right)\right)\varepsilon\\
&=\left(3\lambda_i-2+\lambda_i 2^{-n/2}\right)\varepsilon >0.
\end{split}
\label{eq:right-replace}
\end{equation}
Then the second statement is proved.
\end{proof}

\subsection{Runtime Analysis}
Theorem~\ref{theo:ws-global-values} reveals that, when $H$ is not even, the union of the optimal solution sets of all subproblems contains solutions with at most four distinct values of $|x'|_1$, namely $\{0,\lceil\sqrt n \rceil, \lfloor n/2-\sqrt n \rfloor, n/2\}$. Clearly, this set of values falls far short of covering the entire interval $[0..n/2]$, which is the necessary and sufficient condition for an additive $\eps$-approximation from Lemma~\ref{lem:approx-condition}. Moreover, the distribution is highly non-uniform (no point from the interval $(\lceil\sqrt n \rceil, \lfloor n/2-\sqrt n \rfloor)$ is represented). Therefore, if one follows the two-stage analysis framework of~\cite{DoerrKW24}, the second stage (which relies on jumps from already covered points to uncovered ones) would face a considerable difficulty: generating a solution with an intermediate $|x'|_1$ value at distance $\Theta(n)$ from the existing ones would require an expected number of iterations at least $n^{\Theta(n)}$.

The above negative observation does not necessarily imply that the algorithm cannot achieve a good runtime in practice. Following the analysis approach of~\cite{ZhangZZD26}, one may attempt to analyze the probability that an $\eps$-approximation is found during the first hitting time of the optimal solution for each subproblem (except for the $(H/2)$-th subproblem when $H$ is even). However, the proofs in~\cite{ZhangZZD26} require all subproblems (except for the $(H/2)$-th subproblem when $H$ is even) to have the  monotonic structure. However, the complex landscape revealed by Theorem~\ref{theo:ws-global-values} (e.g., the multimodal behavior when $\Delta_{\lambda_i}^{L}=0$ or $\Delta_{\lambda_i}^{R}=0$) renders this idea not directly applicable.

Fortunately, the considered subproblems in Lemma~\ref{lem:acc-one-layer-prog} exhibit a monotone trend (a weaker property than the monotonicity used in~\cite{ZhangZZD26}). Hence, we consider the first hitting time of the optimal solution for this selected subset of subproblems. Specifically, we focus on subproblem indices $i\in([0,H/3]\cup[\tfrac23 H,H])\cap \N$, which includes $\Theta(H)$ subproblems. Then our runtime result (Theorem~\ref{theo:MOEAD-runtime}) is obtained via the following  proof idea. For a specific value $j\in[0..n']$ of $|x'|_1$, we consider the probability that $j$ is missed during the process in which any one of these subproblems evolves from its initial solution to its optimum. With sufficiently many properly initialized subproblems, the probability that $j$ is ever reached during their optimization processes can be made $1-o(1)$. A union bound over all $j\in[0..n']$ then yields that, with probability $1-o(1)$, the algorithm finds an $\eps$-approximation.

Note here that, to bound the miss probability for each $j$, we need more general upper bounds, compared to those in \cite{ZhangZZD26}, on the probability that, under standard bit-wise mutation, the number of ones in the first half of the offspring deviates beyond a given threshold by a specified amount, when crossing from either direction (See the following lemma). The proof idea is as follows. We separately count the one-bits in $x'$ flipped to $0$ and the zero-bits in $x'$ flipped to $1$ by the standard bit-wise mutation operator.
Their difference determines the change in $|y'|_1$, which allows us to bound the probability that $|y'|_1$ crosses a given threshold and deviates beyond it by at least $d$ from either direction.

\begin{lemma}
\label{lem:one-trajectory-hit-pro}
Let \(n \in \mathbb N_+\) be even and let \(n'=n/2\). Let \(x\in\{0,1\}^n\) and \(y\) be the offspring generated from \(x\) by standard bitwise mutation.
The following two statements hold.

\begin{enumerate}
\item For any integer \(1\le j\le n'/2\) and \(d\ge1\), if \(|x'|_1>j\), then
    \[
    \Pr\left[|y'|_1\le j-d\mid |y'|_1\le j\right]
    \le
    \left(\frac{j}{(|x'|_1-j+1)(n-1)}\right)^d.
    \]
    \item For any integer \(n'/2\le j\le n'-1\) and \(d\ge1\), if \(|x'|_1<j\), then
    \[
    \Pr\left[|y'|_1\ge j+d\mid |y'|_1\ge j\right]
    \le
    \left(\frac{n'-j}{(j-|x'|_1+1)(n-1)}\right)^d.
    \]
\end{enumerate}
\end{lemma}

\begin{proof}
We first prove the first statement.
Consider an \(x\) with \(|x'|_1>j, j\in[1,n'/2]\cap\mathbb{N}\). Let \(X\) be the number of one-bits in \(x'\) flipped to \(0\), and let \(Y\) be the number of zero-bits in \(x'\) flipped to \(1\) after the standard bitwise mutation. Then for any \(q\in \left[0..|x'|_0\right]\), we know
\[
\begin{aligned}
&\Pr\left[|y'|_1\le j\mid Y=q\right]
=
\Pr\left[X\ge |x'|_1-j+q\right]\\
&=
\sum_{\ell=|x'|_1-j+q}^{|x'|_1}
\binom {|x'|_1}\ell
\left(\frac1n\right)^\ell
\left(1-\frac1n\right)^{|x'|_1-\ell},
\end{aligned}
\]
and \[
\begin{aligned}
&\Pr\left[|y'|_1\le j-d\mid Y=q\right]
=
\Pr\left[X\ge |x'|_1-j+q+d\right]\\
&=
\sum_{\ell=|x'|_1-j+q+d}^{|x'|_1}
\binom {|x'|_1}\ell
\left(\frac1n\right)^\ell
\left(1-\frac1n\right)^{|x'|_1-\ell}.
\end{aligned}
\]
Let
\(u_\ell=\binom {|x'|_1}\ell
\left(\frac1n\right)^\ell
\left(1-\frac1n\right)^{|x'|_1-\ell}\),
where \(\ell \in \left[|x'|_1-j+q..|x'|_1\right]\).
Then
\begin{equation}
\begin{aligned}
&\frac{u_{\ell+1}}{u_\ell}
=\frac{\binom {|x'|_1}{\ell+1}
\left(\frac1n\right)^{\ell+1}
\left(1-\frac1n\right)^{|x'|_1-(\ell+1)}}{\binom {|x'|_1}\ell
\left(\frac1n\right)^\ell
\left(1-\frac1n\right)^{|x'|_1-\ell}}
=
\frac{|x'|_1-\ell}{\ell+1}\cdot\frac{\frac 1n}{1-\frac 1n}\\
&=
\frac{|x'|_1-\ell}{(\ell+1)(n-1)}
\le
\frac{j-q}{\left(|x'|_1-j+q+1\right)(n-1)}\\
&\le
\frac{j}{\left(|x'|_1-j+1\right)(n-1)},
\end{aligned}
\label{eq:ratio-reduction}
\end{equation}
where the first inequality uses \(\ell \ge |x'|_1-j+q\), and the second inequality follows from \(j-q\le j\) and \(|x'|_1-j+q+1\ge |x'|_1-j+1>0\).
Hence,
\begin{equation}
\label{eq:pro-upper-bound}
\begin{aligned}
&\Pr\left[|y'|_1\le j-d\mid Y=q\right] \\
&=
\sum_{\ell=|x'|_1-j+q+d}^{|x'|_1}u_\ell
\le
\left(\frac{j}{\left(|x'|_1-j+1\right)(n-1)}\right)^d\cdot
\sum_{\ell=|x'|_1-j+q}^{|x'|_1-d}u_\ell \\
&\le
\left(\frac{j}{\left(|x'|_1-j+1\right)(n-1)}\right)^d\cdot
\sum_{\ell=|x'|_1-j+q}^{|x'|_1}u_\ell \\
&=
\left(\frac{j}{\left(|x'|_1-j+1\right)(n-1)}\right)^d\cdot
\Pr\left[|y'|_1\le j\mid Y=q\right],
\end{aligned}
\end{equation}
where the first inequality uses \[
u_{\ell+d}\le
\left(\frac{j}{\left(|x'|_1-j+1\right)(n-1)}\right)^d u_\ell
\] from \eqref{eq:ratio-reduction} for every \(\ell\ge |x'|_1-j+q\).
Therefore,
\[
\begin{aligned}
&\Pr\left[|y'|_1\le j-d\mid |y'|_1\le j\right] =
\frac{\Pr\left[|y'|_1\le j-d\right]}
{\Pr\left[|y'|_1\le j\right]} \\
&=
\frac{
\sum_{q=0}^{n'-|x'|_1}
\Pr[Y=q]\Pr\left[|y'|_1\le j-d\mid Y=q\right]}
{\Pr\left[|y'|_1\le j\right]} \\
&\le
\left(\frac{j}{\left(|x'|_1-j+1\right)(n-1)}\right)^d\cdot \frac{
\sum_{q=0}^{n'-|x'|_1}
\Pr[Y=q]\Pr\left[|y'|_1\le j\mid Y=q\right]}
{\Pr\left[|y'|_1\le j\right]} \\
&=
\left(\frac{j}{\left(|x'|_1-j+1\right)(n-1)}\right)^d,
\end{aligned}
\]
where the inequality uses \eqref{eq:pro-upper-bound} and the last equality uses the law of total probability. Then the first statement is proved.

Analogously, for \(x\) with \(|x'|_1<j, j\in [n'/2, n'-1]\cap\mathbb{N}\) and for any \(q\in \left[0..|x'|_1\right]\), let \(v_\ell=\binom{n'-|x'|_1}{\ell}\left(\frac1n\right)^\ell\left(1-\frac1n\right)^{n'-|x'|_1-\ell}\), where \(\ell\in \left[j-|x'|_1+q..n'-|x'|_1\right]\). Then we have
\[
\Pr\left[|y'|_1\ge j+d\mid X=q\right]
\le\left(\frac{n'-j}{\left(j-|x'|_1+1\right)(n-1)}\right)^d\cdot
\Pr\left[|y'|_1\ge j\mid X=q\right].
\]
By the law of total probability over \(X\), we further obtain
\begin{equation*}
\Pr\left[|y'|_1\ge j+d\mid |y'|_1\ge j\right]
\le\left(\frac{n'-j}{\left(j-|x'|_1+1\right)(n-1)}\right)^d. \qedhere
\end{equation*}
\end{proof}

We first establish the time required for all of the aforementioned subproblems in Corollary~\ref{cor:biased-subproblem-optimal-sets} to reach their respective optimal solutions.

\begin{lemma}
\label{lem:ws-all-subproblems-boundary-optima-hp}
Let \(n\ge20\), \(\gamma>0\), \(n'=n/2\) and \(H\le(n')^{\gamma}-1\). Consider using MOEA/D with weighted-sum decomposition and standard bitwise mutation to maximize \(\LF'_\varepsilon\). Let \(T'\) denote the first time when every subproblem in \(\left[0..\lfloor H/3\rfloor\right] \cup \left[\lceil2H/3\rceil..H\right]\) has reached its corresponding optimum, that is, for the solution \(x\) of the \(i\)-th subproblem satisfies \(|x'|_1=0\) if \(i\le H/3\), and satisfies \(|x'|_1=n'\) if \(i\ge 2H/3\). Then \[{E}\left[T'\right] \le2e(1+(\gamma+1)\ln n')n'.\]
\end{lemma}

\begin{proof}
For \(i\in \left[0,H/3\right]\cap\mathbb{N}\), let \(T_i\) denote the first time when the solution \(x\) of the \(i\)-th subproblem has its \(|x'|=0\). We partition the search space \(\{0,1\}^n\) into \(A_k= \{x\mid |x'|_0 = k\}, k\in [0..n']\). From Lemma~\ref{lem:acc-one-layer-prog}, we know that for all \(k_1, k_2 \in [0..n']\) with \(k_1 < k_2\), and all \(x\in A_{k_1}\), \(y\in A_{k_2}\), we have \(g_{\lambda_i}(x) < g_{\lambda_i}(y)\), where \(g_{\lambda_i}\) is defined as in Theorem~\ref{theo:weighted-sum}. If at some iteration the best-so-far solution w.r.t. \(g_{\lambda_i}\) is in \(A_{k_0}\), for some \({k_0}\in \left[0..n'-1\right]\), then the probability of generating an offspring in \(A_{\ge k_0 + 1} := \bigcup^{n'}_{\ell = k_0+1}A_\ell\), which will enter into the next generation, is at least
\[
(n'-k_0)\cdot \frac{1}{n}\left(1-\frac{1}{n}\right)^{n-1}
\ge \frac{n'-k_0}{en}.
\]
Hence, the domination version of the fitness level method~\cite[Theorem~1.8.6]{Doerr20probtools} gives
\[
T_i
\preceq
\sum_{\ell=0}^{n'-1}\mathrm{Geom}\left(\frac{n'-\ell}{en}\right)
=\sum_{\ell=1}^{n'}\mathrm{Geom}\left(\frac{\ell}{en}\right)
=\sum_{\ell=1}^{n'}\mathrm{Geom}\left(\frac{\ell}{2en'}\right),
\]
where all sums are sums of independent geometric random variables.

For \(i\in [2H/3,H]\cap\mathbb{N}\), let \(\widetilde{T_i}\) denote the first time when the solution \(x\) of the \(i\)-th subproblem has its \(|x'|_1 = n'\). We partition \(\{0,1\}^n\) into \(\widetilde{A_k} =\{x\mid |x'|_1=k\}, k\in[0..n']\). Analogously, we have
\[
\widetilde{T_i}\preceq
\sum_{\ell=1}^{n'}\mathrm{Geom}\left(\frac{\ell}{2en'}\right).
\]

Let \(\{i_1,\ldots,i_m\} = \left(\left[0,H/3\right]\cup\left[2H/3,H\right]\right)\cap \mathbb{N}\) with \(i_a<i_b\) for any \(a<b\). Let \(X_1,\dots, X_{n'}, X_{n'+1}, \dots ,X_{2n'}, \dots, X_{(m-1)n'+1}, \dots, X_{mn'}\) be independent geometric random variables with success probabilities \(p_1, \dots, p_{mn'}\), where \(p_{(s-1)n'+\ell}= {\ell}/({2en'})\) for \(\ell\in[1..n']\) and \(s\in[1..m]\). Let \(Y_s = \sum^{sn'}_{\ell = (s-1)n'+1}X_\ell, s\in[1..m]\).
Then from the above analyses, we know that \(T_{i_s}\preceq Y_s\) for all \(s\in [1..m]\). Since the neighbor size is set to be \(1\) in Algorithm~\ref{alg:moead}, we know that \(T_{i_1},\dots T_{i_s}\) are mutually independent. Then we have that \[
\begin{aligned}
\Pr\left[\max_{s\in [1..m]} T_{i_s} < t\right]=
\prod_{s=1}^{m} \Pr[T_{i_s}<t] \ge
\prod_{s=1}^{m} \Pr[Y_{s}<t] =
\Pr\left[\max_{s\in [1..m]} Y_{s} < t\right]
\end{aligned}
\]
holds for all \(t>0\). Hence, \(T'=\max_{s\in[1..m]}T_{i_s}\preceq \max_{s\in [1..m]} Y_s\).
Since \(m\le H+1 \le {(n')}^{(\gamma+1)-1}\), from~\cite[Lemma~4]{ZhangZZD26}, we have
\begin{equation*}
    E\left[T'\right] \le E\left[\max_{s\in[1..m]}Y_s\right] \le 2e(1+(\gamma+1)\ln n')n'. \qedhere
\end{equation*}
\end{proof}

Subsequently, we shall estimate the probability that an additive $\eps$-approximation is reached by $P$ within $T'$ iterations. To this end, we start with the initial states. The following lemma shows that, among the subproblems considered in Corollary~\ref{cor:biased-subproblem-optimal-sets}, with high probability, $\Theta(H)$ of them are initialized with $|x'|_1$ in the desired range (see the ranges in $I_L$ and $I_R$ in the lemma).

\begin{lemma}
\label{lem:good-initialization}
Let \(n \ge 72\) and \(n'= n/2\). Consider the MOEA/D decomposes \LF$'_\eps$ into \(H+1\) single-objective subproblems. Let \(x_i\) denote the initial solution of the \(i\)-th subproblem, \(i \in [0..H]\). For the initial iteration, let \(I_L = \left\{i\le\frac 13H\mid |x_i'|_1\in\left(\frac {1}2n',\frac{3}{4}n'\right]\right\}\) and \(I_R = \left\{i\ge\frac 23 H\mid |x_i'|_1\in\left[\frac {1}4n',\frac {1}2n'\right)\right\}\), then
\[
\Pr\left[\min\{|I_L|,|I_R|\}>\tfrac 1{48}H\right]
\ge
1-2\exp\left(-\tfrac{3}{128}H\right).
\]
\end{lemma}

\begin{proof}
Since \(|x_i'|_1\sim \operatorname{Bin}(n', 1/2)\), then \(\Pr[|x_i'|_1=n'/2]=0\) if \(n'\) is odd, and \(\Pr[|x_i'|_1=n'/2]=\binom{n'}{n'/2}(1/2)^{n'}\) if \(n'\) is even.
Using \(\binom{n'}{n'/2}\le 2^{n'}\sqrt{\frac{2}{n'}}\) for \(n'\) being even~\cite[Lemma~1.4.9]{Doerr20probtools}, we know that
\begin{equation}
    \Pr\left[|x_i'|_1 =\frac {1}{2}n'\right] \le \sqrt{\frac {2}{{n'}}}
    \label{eq:bino-coeff-formula}
\end{equation}
holds for all \(n'\). Also from \(|x_i'|_1\sim \operatorname{Bin}(n', 1/2)\), we have
\begin{equation}
    \Pr\left[|x_i'|_1\ge \tfrac {1}2 n'\right]\ge \tfrac 12
\label{eq:bin-symmetry}
\end{equation}
and \(E\left[|x_i'|_1\right] = n'/2\). Then from the additive Chernoff bound~\cite[Theorem~1.10.7]{Doerr20probtools}, we have
\begin{equation}
\begin{aligned}
\Pr\left[|x_i'|_1\ge \tfrac{3}{4}n'\right]
&\le
\exp\left(-\frac{2(n'/4)^2}{{n'}}\right)
=
\exp\left(-\tfrac {1}8n'\right).
\end{aligned}
\label{eq:chernoff-bound}
\end{equation}
Then with \eqref{eq:bino-coeff-formula}, \eqref{eq:bin-symmetry} and \eqref{eq:chernoff-bound}, we have
\begin{align*}
\Pr\left[
|x_i'|_1\in\left(\tfrac {1}2n',\tfrac{3}{4}n'\right]
\right]
&\ge
\Pr\left[|x_i'|_1\ge \tfrac {1}2n'\right]
-
\Pr\left[|x_i'|_1= \tfrac {1}2n'\right]
-
\Pr\left[|x_i'|_1\ge \tfrac{3}{4}n'\right] \\
&\ge
\tfrac12-\sqrt{\tfrac{2}{{n'}}}-\exp\left(-\tfrac {1}8 n'\right)
\ge \tfrac12 - \sqrt{\tfrac{1}{18}} -\exp\left(-\tfrac{9}{2}\right)\ge
\tfrac14.
\end{align*}
Hence,
\begingroup
\thickmuskip=3mu
\medmuskip=3mu
\[
\begin{aligned}
    E\left[|I_L|\right]
=
{E}\left[\sum_{i\le H/3}
\mathbf{1}_{\left\{|(x_i^0)'|_1\in\left(\frac12 n',\frac34 n'\right]\right\}}
\right]=
\sum_{i\le H/3}
\Pr\left[
|(x_i^0)'|_1\in\left(\tfrac12 n',\tfrac34 n'\right]
\right]
\ge
\tfrac 1{12}H.
\end{aligned}
\]
\endgroup
The multiplicative Chernoff bound~\cite[Theorem~1.10.5] {Doerr20probtools} gives
\[
\begin{aligned}
\Pr\left[|I_L|\le \tfrac 1{48}H\right]
&\le
\Pr\left[|I_L|\le \tfrac14E\left[|I_L|\right]\right]
\le
\exp\left(-\tfrac{(3/4)^2}{2}E\left[|I_L|\right]\right)\\
&\le \exp\left(-\tfrac{(3/4)^2}{2}\cdot\tfrac{1}{12}H\right)
\le
\exp\left(-\tfrac{3}{128}H\right).
\end{aligned}
\]

Analogously, we have \(\Pr\left[|x_i'|_1\in\left[\tfrac {1}4 n',\tfrac {1}2 n'\right)\right]
\ge
\tfrac14,
\) and \(\Pr\left[|I_R|\le \frac 1{48}H\right]\le \exp\left(-\frac{3}{128}H\right)\). Thus,
\[
\Pr\left[\min\left\{|I_L|, |I_R|\right\}\le \tfrac 1{48}H\right]
\le
2\exp\left(-\tfrac{3}{128}H\right).
\]
Then this lemma is proved.
\end{proof}

From the desired initial states above, we bound the probability that a given value of $|x'|_1$ is never reached by any of these considered subproblems within $T'$ iterations. The proof combines the monotone trend of the considered subproblems with
the independence induced by setting the neighborhood size to $1$. The
former allows Lemma~\ref{lem:one-trajectory-hit-pro} to bound the
probability that the offspring generated at the first crossing does not
attain the given value of $|x'|_1$. The latter, by independence, allows us to multiply the per-subproblem failure probabilities, giving the desired bound.

\begin{lemma}
\label{lem:fixed-layer-missed}
Let \(n'=n/2\). Consider using MOEA/D with weighted-sum
decomposition and standard bitwise mutation to maximize \(\LF'_{\varepsilon}\).
Let \(I_L\) and \(I_R\) be defined as in Lemma~\ref{lem:good-initialization}
and assume \(\min\{|I_L|,|I_R|\}> H/48\). Let \(T'\) be defined as in
Lemma~\ref{lem:ws-all-subproblems-boundary-optima-hp}. Then, for any fixed
integer \(j \in [0..n']\), the probability that no subproblem
\(i\in I_L\cup I_R\) ever has its solution \(x\) with
\(|x'|_1=j\) within the first \(T'\) iterations is at most
\(\exp(-H/64)\).
\end{lemma}

\begin{proof}
For \(j\in[1,n'/2]\cap\mathbb{N}\), we pessimistically estimate the probability that
at least one subproblem in \(I_L\) has its solution \(x\) with
\(|x'|_1=j\) within the first \(T'\) iterations. Let \(i\in I_L\).
We call a success if the \(i\)-th subproblem has a desired solution before
its corresponding solution has its first half bits of \(0^{n'}\). By the
definition of \(I_L\), we know that the \(i\)-th subproblem starts from a
solution \(x\) with \(|x'|_1>\frac{n'}{2}>j\). From Lemma~\ref{lem:acc-one-layer-prog}
and the selection operator (Steps~\ref{line:ws-acceptance-update}-\ref{line:acceptance-condition})
in Algorithm~\ref{alg:moead}, we know that the number of ones in the first half
bit positions of the solution w.r.t. the \(i\)-th subproblem will not increase.
Hence, the success is only witnessed at the first time an offspring \(y\)
with \(|y'|_1\le j\) is generated from some solution \(x\) with
\(|x'|_1>j\). From Lemma~\ref{lem:one-trajectory-hit-pro}, we know that the
success probability w.r.t. the \(i\)-th subproblem is
\[
\begin{aligned}
    \Pr[|y'|_1=j\mid |y'|_1\le j]&\ge 1- \frac{j}{(|x'|_1-j+1)(n-1)}\\&\ge 1- \frac {\frac n4}{2(n-1)}\ge 1-\frac 14 = \frac 34,
\end{aligned}
\]
where the second inequality uses \(j\le \frac {n'}2\le \frac n4\) and \(|x'|_1-j\ge1\) for \(|x'|_1>j\) and the last inequality uses \(2(n-1)\ge n\) for \(n\ge 2\). 
Since we set the neighbor size of 1, we know that the solving processes in
different subproblems are independent. Hence, the probability that no success
happens among all subproblems in \(I_L\) is at most
\[
\left(1-\tfrac 34\right)^{|I_L|}
=\exp\left(|I_L|\ln\left(1-\tfrac 34\right)\right)
<\exp\left(-\tfrac 34|I_L|\right)
<\exp\left(-\tfrac 1{64}H\right),
\]
where the second inequality uses our assumption \(|I_L|>H/48\).

Analogously, we easily prove that for \(j\in[n'/2,n'-1]\cap\mathbb{N}\), the probability that no subproblem in \(I_R\) ever has a solution with \(|y'|_1=j\) before corresponding solution has its first half bits of \(1^{n'}\) (thus within the first \(T'\) iterations) is at most \(\exp(-H/64)\). For \(j=0\) or \(j=n'\), such a probability is 0 by the definition of \(T'\). Then the claim holds as well.
\end{proof}

Recalling the $\eps$-approximation condition in Lemma~\ref{lem:approx-condition}, and from Lemmas~\ref{lem:good-initialization} and~\ref{lem:fixed-layer-missed}, we obtain the following runtime theorem for \MOD with weighted-sum decomposition to obtain an additive $\eps$-approximation of the Pareto front of $\LF'_\eps$.

\begin{theorem}
\label{theo:MOEAD-runtime}
Let \(n\ge72\) and \(n'=n/2\). Let \(c >64\), \(\gamma>0\), and \(c\ln n \le H \le (n')^{\gamma}-1\). Consider using MOEA/D with weighted-sum decomposition and standard bitwise mutation to maximize \(\LF'_{\varepsilon}\). Conditional on an event that happens with probability at least \(1- n^{1-\frac {1}{64}c} \), \(P\) is an additive \(\varepsilon\)-approximation within \[2e(H+1)(1+(\gamma+1)\ln n')n'\] expected function evaluations.
\end{theorem}

\begin{proof}
For \(j\in[0..n']\), let \(A_j\) denote the event that \(P\) at least once contains at least one solution \(x\) satisfying \(|x'|_1=j\) within the first \(T'\) iterations.
Then from Lemmas~\ref{lem:approx-condition} and ~\ref{lem:external-non-archive}, we know that \(\bigcap_{j=0}^{n'}A_j\) implies that \(P\) will become an additive \(\varepsilon\)-approximation of \(\LF_{\varepsilon}'\) in at most \(T'\) iterations. In the following, we will estimate \(\Pr\left[\bigcap_{j=0}^{{n'}}A_j \right] \).

Recall \(I_L\) and \(I_R\) defined in Lemma~\ref{lem:good-initialization}.
Let \(\mathcal F\) denote the event that \(\min\{|I_L|,|I_R|\}> H/{48}\). Let \(B_j\) denote the event that at least one subproblem in \(I_L\cup I_R\) has its solution \(x\) with \(|x'|_1=j\) at least once within the first \(T'\) iterations. Then from Lemma~\ref{lem:fixed-layer-missed}, we have \(\Pr\left[\overline {B_j}\mid \mathcal{F}\right] \le \exp (-H/64)\). Since every solution is Pareto optimal from Lemma~\ref{lem:LF-pareto-optimal} and will enter into \(P\) once generated, we know \(B_j \subseteq A_j\) and thus \(\overline {A_j} \subseteq \overline {B_j}\). Hence
\[
\begin{aligned}
&\Pr\left[\bigcap_{j=0}^{{n'}}A_j \right]
=
1-\Pr\left[\bigcup_{j=0}^{{n'}}\overline{A_j} \right] \\
&=1-\Pr\left[\bigcup_{j=0}^{{n'}}\overline{A_j}\bigm|\mathcal{F}\right]\Pr\left[ {\mathcal{F}}\right] -\Pr\left[\bigcup_{j=0}^{{n'}}\overline{A_j}\bigm| \overline {\mathcal{F}}\right]\Pr\left[\overline {\mathcal{F}}\right]\\
&\ge 1- \Pr\left[\bigcup_{j=0}^{{n'}}\overline{A_j} \bigm| \mathcal F \right] -\Pr\left[\overline {\mathcal F}\right]
\ge
1-\sum_{j=0}^{{n'}}\Pr\left[\overline{A_j} \mid\mathcal F\right] -\Pr\left[\overline {\mathcal F}\right] \\
&\ge 1-\sum_{j=0}^{{n'}}\Pr\left[\overline{B_j} \mid \mathcal F\right] -\Pr\left[\overline {\mathcal F}\right]
\ge
1-(n'+1)\exp\left(-\tfrac{1}{64}H\right) - 2\exp\left(-\tfrac{3}{128}H\right)\\
&\ge1-(n'+3)\exp\left(-\tfrac{1}{64}H\right)
\ge 1-n\exp\left(-\tfrac{1}{64}c\ln n\right)=1-n^{1-\frac{1}{64}c},
\end{aligned}
\]
where the second inequality uses union bound~\cite[Lemma~1.5.1]{Doerr20probtools}, the fourth inequality is from Lemmas~\ref{lem:good-initialization} and ~\ref{lem:fixed-layer-missed}, and the last inequality uses \(H>c\ln n\) and \(n'+3\le n\) for \(n\ge 72\).

With the fact that \(H+1\) function evaluations are conducted in each iterations and Lemma~\ref{lem:ws-all-subproblems-boundary-optima-hp}, this theorem is proved.
\end{proof}

Setting $\Theta(\log n)$ subproblems, Theorem~\ref{theo:MOEAD-runtime} shows that, with probability \(1-o(1)\), \(P\) reaches an additive \(\varepsilon\)-approximation within \(O(n\log^2 n)\) conditional expected function evaluations. Compared with the $O(n^2\log n)$ approximation-runtime upper bounds established by Li et al.~\cite{LiZZD25} for \NSGA, \NSGAT, \SMS, and \SPEA, this yields a $\Theta(n/\log n)$ improvement in the proven runtime upper bounds.

\section{\texorpdfstring{\(O(n^{{3}/{2}}\log^2 n)\) Runtime for the Tchebycheff Decomposition}{O(n to the 3/2 log squared n) Runtime for the Tchebycheff Decomposition}}
\label{sec:tchebycheff}
In this section,
we will show that  the \MOD using the Tchebycheff decomposition will reach an additive $\eps$-approximation in an expected runtime of $O(n^{3/2}\log^2 n)$ (conditional on a high-probability event).

\subsection{Constructed Subproblems}
Recalling the Tchebycheff decomposition introduced in Section~\ref{subsec:moead}, we know that for the maximization of $\LF'_\varepsilon$, the $i$-th subproblem (with weight $\lambda_i=i/H, i\in [0..H]$) is to minimize
\begin{equation}
\begin{aligned}
h_{\lambda_i}(x\mid  z^*)
=\max\left\{
\lambda_i\left(z_1^*-\LF'_{\varepsilon,1}(x)\right),
(1-\lambda_i)\left(z_2^*-\LF'_{\varepsilon,2}(x)\right)
\right\}
\end{aligned}
\label{eq:i-th-tch-subproblem}
\end{equation}
over $\{0,1\}^n$. During the optimization process, $z^*_i \ge \LF'_{\eps,i}, i\in\{1,2\}$ always holds. It follows that for two extreme weights $\lambda_0=0$ and $\lambda_H=1$,
minimizing (\ref{eq:i-th-tch-subproblem}) is equivalent to maximizing $\LF'_{\eps,2}$ and $\LF'_{\eps,1}$, respectively. Consequently, the optimal sets for the $0$-th and $H$-th subproblems are $\{x\mid x'=0^{n/2}\}$ and $\{x\mid x'=1^{n/2}\}$, respectively. Once both subproblems reach their optima, $z^*=(n\eps,n\eps)$ is fixed thereafter. In addition, the following lemma shows the monotone trend of $\LF'_{\eps,2}$ and $\LF'_{\eps,1}$ w.r.t. $|x'|_1$.
\begin{lemma}
\label{lem:LF-1-2-monotonicity}
Let \(x,y\in\{0,1\}^n\). If \(|y'|_1>|x'|_1\), then \(LF'_{\varepsilon,1}(y)>LF'_{\varepsilon,1}(x)\) and \(LF'_{\varepsilon,2}(y)<LF'_{\varepsilon,2}(x)\).
\end{lemma}

\begin{proof}
For any \(z\in\{0,1\}^n\), by the definition of \LF$'_\eps$, we easily know that
\begin{equation}
2|z'|_1\varepsilon
\le
LF'_{\varepsilon,1}(z)
\le
\left(2|z'|_1+1-2^{-n/2}\right)\varepsilon,
\label{eq:LF-1-range}
\end{equation}
and
\begin{equation}
2|z'|_0\varepsilon
\le
LF'_{\varepsilon,2}(z)
\le
\left(2|z'|_0+1-2^{-n/2}\right)\varepsilon.
\label{eq:LF-2-range}
\end{equation}

Since \(|y'|_1>|x'|_1\), then \(|y'|_1-|x'|_1\ge 1\). With~\eqref{eq:LF-1-range}, we have
\begin{equation}
\begin{aligned}
LF'&_{\varepsilon,1}(y)-LF'_{\varepsilon,1}(x) \ge 2|y'|_1\varepsilon-\left(2|x'|_1+1-2^{-n/2}\right)\varepsilon \\
&\ge 2\left(|y'|_1-|x'|_1\right)\varepsilon- \left(1-2^{-n/2}\right)\varepsilon \\
&\ge 2\varepsilon-\left(1-2^{-n/2}\right)\varepsilon = \left(1+2^{-n/2}\right)\varepsilon>0.
\end{aligned}
\label{eq:LF-x-y-1}
\end{equation}
Besides, with~\eqref{eq:LF-2-range}, we have
\begin{equation}
\begin{aligned}
LF'&_{\varepsilon,2}(y)-LF'_{\varepsilon,2}(x) \le \left(2|y'|_0+1-2^{-n/2}\right)\varepsilon-2|x'|_0\varepsilon \\
&=\left(2\left(\frac n2-|y'|_1\right) +1-2^{-n/2}\right)\varepsilon -2\left(\frac n2-|x'|_1\right)\varepsilon \\
&= 2\left(|x'|_1-|y'|_1\right)\varepsilon+ \left(1-2^{-n/2}\right)\varepsilon \le -2\varepsilon+\left(1-2^{-n/2}\right)\varepsilon \\
&= -\left(1+2^{-n/2}\right)\varepsilon<0.
\end{aligned}
\label{eq:LF-x-y-2}
\end{equation}
With \eqref{eq:LF-x-y-1} and \eqref{eq:LF-x-y-2}, this lemma is proved.
\end{proof}

For any $i$-th subproblem with $i\in[1..H-1]$, however, the landscape of (\ref{eq:i-th-tch-subproblem}) becomes  complicated, depending heavily on both $|x'|_1$ and $x''$. Consequently, its optimal set is therefore not easy to characterize, and the monotone trend in $|x'|_1$ does not hold in general. Fortunately, when $z^*=(n\eps,n\eps)$ and we restrict to suitable thresholds, the monotone trend is restored (see the following lemma), which is sufficient for our later analysis.
\begin{lemma}
\label{lem:tch-acc}
    Let the reference point \(z^*= (n\varepsilon, n\varepsilon)\).
    Consider using the MOEA/D with Tchebycheff decomposition to maximize \(\LF'_\varepsilon\). Let \(i\in[0..H]\), \(L_i=\left\lfloor {i(n-(1-2^{-n/2}))}/{2H}\right\rfloor\), and \(R_i=\left\lceil {\left((1-2^{-n/2})+\frac{i}{H}\left(n-\left(1-2^{-n/2}\right)\right)\right)}/2\right\rceil\). Then for any two solutions \(x,y\in \{0,1\}^n\), \(h_{\lambda_i}(x)>h_{\lambda_i}(y)\) holds if \(|x'|_1<|y'|_1\le L_i\) for \(i\in [1..H]\) or if \(|x'|_1>|y'|_1\ge R_i\) for \(i\in[0..H-1]\).
\end{lemma}

\begin{proof}
    We first consider \(|x'|_1<|y'|_1\le L_i,i\in[1..H]\). For any \(z\in\{0,1\}^n\) with \(|z'|_1\le L_i\), we know
\[
\begin{aligned}
\frac{i}{H}&\left(n\varepsilon-LF'_{\varepsilon,1}(z)\right)
-
\left(1-\frac{i}{H}\right)
\left(n\varepsilon-LF'_{\varepsilon,2}(z)\right)\\
&\ge
\frac{i}{H}
\left(n\varepsilon-\left(2|z'|_1+1-2^{-n/2}\right)\varepsilon\right)
-
\left(1-\frac{i}{H}\right)
\left(n\varepsilon-2|z'|_0\varepsilon\right)\\
&=\frac{i}{H}
\left(n\varepsilon-\left(2|z'|_1+1-2^{-n/2}\right)\varepsilon\right)-\left(1-\frac{i}{H}\right)\left(n\varepsilon-2\left(\frac n2-|z'|_1\right)\varepsilon\right)\\
&=
\left(
\frac{in}{H}
-
2|z'|_1
-
\frac{i}{H}\left(1-2^{-n/2}\right)
\right)\varepsilon
\ge
\left(
\frac{in}{H}
-
2L_i
-
\frac{i}{H}\left(1-2^{-n/2}\right)
\right)\varepsilon\\
&\ge
\left(
\frac{in}{H}
-
\frac{i\left(n-(1-2^{-n/2})\right)}{H}
-
\frac{i}{H}\left(1-2^{-n/2}\right)
\right)\varepsilon
=0,
\end{aligned}
\]
where the first inequality follows from \eqref{eq:LF-1-range} and
\eqref{eq:LF-2-range}, and the second inequality uses \(|z'|_1\le L_i\).
Then we have \[
h_{\lambda_i}(z)=\frac{i}{H}
\left(n\varepsilon-LF'_{\varepsilon,1}(z)\right). \]
Thus, for the considered \(x\) and \(y\), we have
\begin{equation}
\begin{aligned}
h_{\lambda_i}(x)-h_{\lambda_i}(y)=
\frac{i}{H}LF'_{\varepsilon,1}(y)- \frac{i}{H}LF'_{\varepsilon,1}(x)>0,
\end{aligned}
\label{eq:tch-left}
\end{equation}
where the inequality follows from Lemma~\ref{lem:LF-1-2-monotonicity}.

Now we consider \(|x'|_1>|y'|_1\ge R_i, i\in[0..H-1]\). For any \(z'\in\{0,1\}^n\) with \(|z'|_1\ge R_i\), we have \[
\begin{aligned}
\bigl(&1-\frac{i}{H}\bigr)
\left(n\varepsilon-LF'_{\varepsilon,2}(z)\right)
-
\frac{i}{H}
\left(n\varepsilon-LF'_{\varepsilon,1}(z)\right)\\
&\ge
\left(1-\frac{i}{H}\right)
\left(n\varepsilon-
\left(2|z'|_0+1-2^{-n/2}\right)\varepsilon
\right)
-
\frac{i}{H}
\left(n\varepsilon-2|z'|_1\varepsilon\right)\\
&=\left(1-\frac{i}{H}\right)
\left(n\varepsilon-
\left(2\left(\frac n2-|z'|_1\right)+1-2^{-n/2}\right)\varepsilon
\right)-\frac{i}{H}\left(n\varepsilon-2|z'|_1\varepsilon\right)\\
&=
\left(
2|z'|_1
-
\frac{in}{H}
-
\left(1-\frac{i}{H}\right)
\left(1-2^{-n/2}\right)
\right)\varepsilon\\
&\ge
\left(
2R_i
-
\frac{in}{H}
-
\left(1-\frac{i}{H}\right)
\left(1-2^{-n/2}\right)
\right)\varepsilon\\
&\ge
\left(
1-2^{-n/2}
+
\frac{i\left(n-(1-2^{-n/2})\right)}{H}
-
\frac{in}{H}
-
\left(1-\frac{i}{H}\right)
\left(1-2^{-n/2}\right)
\right)\varepsilon
=0,
\end{aligned}
\]
where the first inequality follows from \eqref{eq:LF-1-range} and \eqref{eq:LF-2-range}.
Thus, for considered \(x\) and \(y\), we have
\begin{equation}
\begin{aligned}
&h_{\lambda_i}(x)-h_{\lambda_i}(y)=
\left(1-\frac{i}{H}\right)
\left(
LF'_{\varepsilon,2}(y)-LF'_{\varepsilon,2}(x)
\right)>0.
\end{aligned}
\label{eq:tch-right}
\end{equation}
With \eqref{eq:tch-left} and \eqref{eq:tch-right}, this lemma is proved.
\end{proof}

\subsection{Runtime Analysis}
As noted earlier, the landscape of (\ref{eq:i-th-tch-subproblem}) is generally complicated, rendering the two-stage analysis of \cite{DoerrKW24,ZhangZZD26} inapplicable to our setting. That approach relies on first characterizing the hitting time of each subproblem optimum, and then the spread from these optima to other Pareto-front points. In our case, however, the optimal sets are hard to determine, hence the first-stage time cannot be bounded. Moreover, the second stage requires the objective value of each subproblem optimum (in our case, the value of $|x'|_1$) to remain unchanged; this requirement, however, is not satisfied here, due to the lack of a monotone trend w.r.t. $|x'|_1$.

The analysis for the weighted-sum decomposition in the previous section is not directly transferable to the Tchebycheff case. That approach bounds, for each $j\in[0..n']$, the probability that $|x'|_1=j$ is missed by certain subproblems; with sufficiently many subproblems, the probability that $j$ is ever reached is $1-o(1)$, thereby establishing the desired $\eps$-approximation performance. This requires, however, a global monotone trend across enough subproblems, which is unavailable here. Also, unlike the independent subproblems in the weighted-sum decomposition (as setting neighborhood size of $1$), the subproblems here are coupled through the reference point $z^*$ until it stabilizes, so that the relevant probabilities cannot be obtained by simple multiplication.

We overcome these obstacles as follows. We partition the aimed values of $|x'|_1=j\in[0..n']$ into cases, each handled by designated subproblems with specified initial states, and analyze the miss probability of each $j$ using only the weak monotone trend from Lemma~\ref{lem:tch-acc}. For example, the $0$-th subproblem is responsible for the range $j\in[0..\ell-1]$, with $\ell=\lceil(a+2)\max\left\{1,n/(2H)\right\}\rceil, a\in \mathbb{N_+}$. The complete allocation and initial-state conditions are given in the following Lemma~\ref{lem:tch-good-init}. For the coupling effect of $z^*$, before it stabilizes, we derive a joint probability upper bound, which is stated in Lemma~\ref{lem:overshoot-pro}.
\begin{lemma}
\label{lem:tch-good-init}
Let \(n\ge24\), \(n'=n/2\), \(a\in \mathbb N_+\), \(b\in[3,n'/4]\cap \mathbb N\), and \(\ell=\lceil(a+2)\max\left\{1,n'/H\right\}\rceil\). Assume that \(\ell\le b\). Let \(i\in[0..H]\). Let \(L_i\) and \(R_i\) be defined as in Lemma~\ref{lem:tch-acc}. Consider the MOEA/D decomposes \LF$'_\eps$ into \(H+1\) single-objective subproblems. Let \(x_i\) denote the initial solution of the \(i\)-th subproblem.
For \(j \in [0..n']\), let \(G_j^{\downarrow}=\{i\in [0..H]\mid |x_i'|_1>j>R_i\}\) and \(G_j^{\uparrow}=\{i\in [0..H]\mid |x_i'|_1<j<L_i\}\). Let \(\mathcal G\) be the event that \(0\in G_{\ell-1}^{\downarrow}\), \(|G_j^{\downarrow}|\ge a\) for all \(j\in[\ell..b]\), \(|G_j^{\downarrow}|\ge {Hb}/{(8n)}\) for all \(j\in[b,n'/2]\cap\mathbb N\), \(|G_j^{\uparrow}|\ge {Hb}/{(8n)}\) for all \(j\in[n'/2,n'-b]\cap\mathbb N\), \(|G_j^{\uparrow}|\ge a\) for all \(j\in[n'-b..n'-\ell]\), and \(H\in G_{n'-\ell+1}^{\uparrow}\). Then
\[
\Pr[\mathcal G]\ge
1-2(H+1)\exp\left(-\frac 1{16}n\right)
-\frac 12n\exp\left(-\frac{Hb}{32n}\right).
\]
\end{lemma}

\begin{proof}
    Since \(|x_i'|_1\sim \operatorname{Bin}(n',1/2)\), we know \(E\left[|x_i'|_1\right]=n'/2\).
    From the additve Chernoff bound~\cite[Theorem~1.10.7]{Doerr20probtools}, we have
    \[
    \Pr\left[|x_i'|_1\ge\tfrac 34n'\right] \le \exp\left(-\frac{2(n'/4)^2}{n'} \right) = \exp \left(-\tfrac 1 {16}n\right).
    \]
    and
    \[
    \Pr\left[|x_i'|_1\le\tfrac 14n'\right] \le \exp\left(-\frac{2(n'/4)^2}{n'} \right) = \exp \left(-\tfrac 1 {16}n\right).
    \]
    Hence, the union bound gives
\begin{equation}
    \begin{aligned}
\Pr&\left[
\forall i\in[0..H],
b<|x_i'|_1<n'-b
\right] \\
&\ge\Pr\left[
\forall i\in[0..H],
\tfrac14 n'<|x_i'|_1<\tfrac34 n'
\right] \\
&=
1-
\Pr\left[
\exists i\in[0..H],
|x_i'|_1\le \tfrac14 n'
\text{ or }
|x_i'|_1\ge \tfrac34 n'
\right] \\
&\ge
1-
\sum_{i=0}^{H}
\Pr\left[
|x_i'|_1\le \tfrac14 n'
\text{ or }
|x_i'|_1
\ge \tfrac34 n'
\right] \\
&\ge
1-
2(H+1)\exp\left(-\tfrac 1{16}n\right),
\end{aligned}
\label{eq:good-init-G-j}
\end{equation}
where the first inequality uses \(b\le \frac 14 n'\) and \(n'-b \ge \frac 34 n'\). In the following, we will consider \(b<|x_i'|_1<n'-b\) holds for all \(i\in[0..H]\).

Since \(|x_0'|_1> b \ge \ell > \ell-1\) as our assumption \(\ell \le b\)  and \(R_0 = 1<\ell-1\), we have \(0 \in G^{\downarrow}_{\ell-1}\).
We note that if \(i\le \frac{H(2j-3)}{n}\) and \(j\in[\ell..n'/2]\),
\[
\begin{aligned}
R_i
&=
\left\lceil
\frac{(1-2^{-n'})+\frac{i}{H}\left(n-(1-2^{-n'})\right)}{2}
\right\rceil \\
&\le
\left\lceil
\frac{(1-2^{-n'})+\frac{2j-3}{n}\left(n-(1-2^{-n'})\right)}{2}
\right\rceil \\
&\le
\frac{(1-2^{-n'})+\frac{2j-3}{n}\left(n-(1-2^{-n'})\right)}{2}+1\\
&=
\frac{1-2^{-n'}+2j-3-\frac{2j-3}{n}(1-2^{-n'})}{2}+1 \\
&=
j-\frac{2^{-n'}}2
-\frac{2j-3}{2n}(1-2^{-n'})
< j,
\end{aligned}
\]
where the last inequality uses \(2j-3\ge 2\ell-3 \ge 2\cdot3-3>0\) as \(j\ge\ell\ge 3\). Let \(I_j^{\downarrow}=\{i\in[0..H]\mid R_i<j\}\), and thus we have \([0, \frac {H(2j-3)}{n}]\cap \mathbb N \subseteq I_j^{\downarrow}\) and
\begin{equation}
|I_j^{\downarrow}|
\ge
\left\lfloor \frac{H(2j-3)}{n}\right\rfloor+1
\ge \frac{H(2j-3)}{n}.
\label{eq:I-j-down-estimate}
\end{equation}
For \(j\in [\ell..b]\), since \(|x_i'|_1>b\ge j\), then \(|G_j^\downarrow|=|I_j^{\downarrow}|\), and thus we have
\begin{equation}
\begin{aligned}
|G_j^\downarrow|&\ge \frac{H(2j-3)}{n}
\ge \frac{H(2\ell-3)}{n}
\ge
\frac{H}{n}\left(2(a+2)\max\left\{1,\frac{n}{2H}\right\}-3\right)\\
&=(a+2)\max\left\{\frac {2H}n,1\right\}-\frac {3H}n
\ge a,
\end{aligned}
\label{eq:G-j-down-l}
\end{equation}
where the last inequality uses \(a+2-\frac{3H}{n}\ge a+\frac12\ge a\) if \(H\le n/2\) and \(\frac{H(2a+1)}{n}>\frac{2a+1}{2}\ge a\) if \(H>n/2\).
Then for \(j\in[b..n'/2]\),
\[
\begin{aligned}
E[|G_j^\downarrow|]
&=
E\left[\sum_{i\in I_j^{\downarrow}}\mathbf{1}_{\{|x_i'|_1>j\}}\right]=
\sum_{i\in I_j^\downarrow}
\Pr\left[|x_i'|_1>j\right]\ge
\sum_{i\in I_j^\downarrow}
\Pr\left[|x_i'|_1>\frac12 n'\right]\\
&=
\sum_{i\in I_j}\left(
\frac12-\frac12\Pr\left[|x_i'|_1=\frac12 n'\right]
\right)\ge\sum_{i\in I_j}\left(
\frac12-\frac12\binom{n'}{\lfloor n'/2\rfloor}\left(\frac 12\right)^{n'}
\right)\\
&\ge
\left(
\frac12-\frac12\sqrt{\frac{2}{n'}}
\right)|I_j^\downarrow|\ge
\frac14 |I_j^\downarrow|\ge
\frac{H(2j-3)}{4n}
\ge
\frac{Hb}{4n},
\end{aligned}
\]
where the first inequality uses \(j\le n'/2\), the second inequality uses \(\Pr\left[|x_i'|_1>\frac12n'\right]=\frac 12 -\frac12\Pr\left[|x_i'|_1=\frac12 n'\right]\) as \(|x_i'|_1\sim \mathrm{Bin}(n',1/2)\), the fourth inequality uses \(\binom{n'}{\lfloor n'/2\rfloor} \le 2^{n'}\sqrt{2/n'}\)~\cite[Lemma~1.4.9]{Doerr20probtools}, the fifth inequality uses~\eqref{eq:I-j-down-estimate}, and the last inequality uses \(j\ge b\ge 3\). Hence, the multiplicative Chernoff bound~\cite[Theorem~1.10.5]{Doerr20probtools} gives
\begin{equation}
\begin{aligned}
\Pr\left[
|G_j^\downarrow|<\frac{Hb}{8n}
\right]
\le
\Pr\left[
|G_j^\downarrow|<\frac12 E[|G_j^\downarrow|]
\right] &\le
\exp\left(
-\frac{1}{8} E[|G_j^\downarrow|]
\right) \\
&\le
\exp\left(
-\frac{Hb}{32n}
\right).
\end{aligned}
\label{eq:G-j-down}
\end{equation}

Analogously, if \(i\ge H-\frac {H(2(n'-j)-3)}n\) and \(j\in\left[n'/2.. n'-\ell\right]\), then
\[
\begin{aligned}
L_i
&=
\left\lfloor
\frac{i\left(n-(1-2^{-n'})\right)}{2H}
\right\rfloor
\ge
\left\lfloor
\left(H-\frac{H(2(n'-j)-3)}{n}\right)\frac{\left(n-(1-2^{-n'})\right)}{2H}
\right\rfloor \\
&=
\left\lfloor
\frac{n-(1-2^{-n'})}{2}
-
\frac{(2(n'-j)-3)(n-(1-2^{-n'}))}{2n}
\right\rfloor\\
&=
\left\lfloor
n'
-\frac{1-2^{-n'}}{2}
-
\frac{2(n'-j)-3}{2}
+
\frac{(2(n'-j)-3)(1-2^{-n'})}{2n}
\right\rfloor \\
&=
\left\lfloor
j+1+\frac{2^{-n'}}{2}
+
\frac{(2(n'-j)-3)(1-2^{-n'})}{2n}
\right\rfloor \ge j+1 > j,
\end{aligned}
\]
where the second inequality uses \(2(n'-j)-3\ge 2\ell-3 \ge 2\cdot3-3>0\) as \(j\le n'-\ell\) and \(\ell\ge3\). Let \(I_j^{\uparrow}=\{i\in [0..H]\mid j<L_i\}\), and thus we have \([H-\frac {H(2(n'-j)-3)}n, H]\cap\mathbb N\subseteq I_j^{\uparrow}\) and
\[|I_j^{\uparrow}|\ge\frac {H(2(n'-j)-3)}{n}. \] Then for \(j\in\left[n'/2.. n'-b\right]\), we obtain \(E[|G_j^{\uparrow}|] \ge \frac {Hb}{4n}\) and
\begin{equation}
    \Pr\left[|G_j^\uparrow|<\frac {Hb}{8n}\right]\le \exp\left(-\frac{Hb}{32n}\right).
\label{eq:G-j-up}
\end{equation}
For \(j\in[n'-b..n'-\ell]\), we have
\begin{equation}
    |G_j^\uparrow|\ge \frac{H(2(n'-j)-3)}{n} \ge \frac{H(2\ell-3)}{n} \ge a.
\label{eq:G-j-up-l}
\end{equation}
Since \(|x_H'|_1<n'-b\le n'-\ell < n'-\ell+1\) and \(L_H=\lfloor n'-(1-2^{-n/2})/2\rfloor=n'-1>n'-\ell+1\), we have \(H\in G^{\uparrow}_{n'-\ell+1}\).
With \eqref{eq:good-init-G-j}, \eqref{eq:G-j-down-l}, \eqref{eq:G-j-down}, \eqref{eq:G-j-up}, \eqref{eq:G-j-up-l},
and the union bound, we obtain
\[
\begin{split}
\Pr[\mathcal G]
&\ge
1-2(H+1)\exp\left(-\frac n{16}\right)  \\
&\quad
-
\sum_{j=b}^{n'/2}
\exp\left(-\frac{Hb}{32n}\right)
-
\sum_{j=n'/2}^{n'-b}
\exp\left(-\frac{Hb}{32n}\right) \\
&\ge
1
-2(H+1)\exp\left(-\frac 1{16}n\right)
-\frac 12n\exp\left(-\frac{Hb}{32n}\right). \qedhere
\end{split}
\]
\end{proof}

To deal with the coupling effect of $z^*$, we provide the following technical lemma that gives a joint overshoot bound under a conditional-independence condition. Together with Lemma~\ref{lem:one-trajectory-hit-pro}, it will be used later to estimate the probability that $P$ reaches an additive $\varepsilon$-approximation of $\mathrm{LF}'_\varepsilon$. \jl{The key idea of the proof is to construct a bounded non-negative supermartingale whose initial value is the desired probability bound and which converges almost surely to the indicator of the joint overshoot event. The desired bound then follows from the bounded convergence theorem.}

\begin{lemma}
\label{lem:overshoot-pro}
Let \(a\) be given. Let \(S_1, S_2, \cdots, S_m\) be \(m\) state variables in an iterative process, and at the \(t\)-th iteration, \(t\in \mathbb{N}\), let \(S_{i,t}\) denote the state of \(S_i, i\in [1..m]\), and let \(\mathbf{S}_t = (S_{1,t}, \cdots, S_{m, t})\) denote the joint state vector. Assume that the iterative process satisfies the following conditions.
\begin{enumerate}
    \item For all \(i\in [1..m]\), \(S_{i,0}<a\).
    \item At any iteration \(t\), the probability distribution of generating a candidate state \(S'_{i,t}\) relies solely in the current state \(S_{i,t}\).
    \item \jl{Let \((\mathcal{F}_t)_{t\geq 0}\) be the filtration representing the history of the process, where \(\mathcal{F}_t\) contains all information available before generating the candidate states at iteration \(t\). Conditional on \(\mathcal{F}_t\), the candidate states \(S'_{1,t},\ldots,S'_{m,t}\) are mutually independent.}
    \item The update rule guarantees that, for all \(i\in [1..m]\), the process will almost surely (with probability \(1\)) generate a candidate state \(S'_{i,t}\ge a\) at some finite iteration \(t\ge 0\), and \(S_{i,t}<a\) holds until the first such
    candidate state is generated.
    \item There exists a constant \(p\in (0,1]\) (which may depend on \(a\)) such that for any state \(s<a\), the probability of generating a candidate state that strictly exceeds this threshold is bounded uniformly. That is, \[
    \Pr\left[S'_{i,t}>a\mid S'_{i,t}\ge a, {S}_{i,t}={s}\right]\le p
    \]
    holds for all \(s<a\) and \(t\in \mathbb{N}\).
\end{enumerate}
    For \(i\in[1..m]\), let \(\tau_i\) denote the first iteration \(t\) at which the process generates a candidate state \(S'_{i,t}\ge a\), and define event \(B_i\) as the occurrence of an overshoot for variable \(S_i\) at time \(\tau_i\) i.e. \(S'_{i,\tau_i}>a\). Then \[
    \Pr\left[\bigcap_{i=1}^{m}B_i\right] \le p^m.
    \]
\end{lemma}

\begin{proof}
     \jl{For each \(i\in[1..m]\) and $t\ge0$, define
    \[Z_{i,t}=\begin{cases}p, & \tau_i\ge t,\\1 & \{\tau_i<t\}\cap B_i,\\0 & \{\tau_i<t\}\cap \overline{B_i}, 
    \end{cases}\]
    and then $Z_{i,t}$ is $\mathcal{F}_t$-measurable. We first show that \begin{equation}
        E[Z_{i,t+1}\mid\mathcal F_t] \le Z_{i,t}
    \label{eq:Z-property}
    \end{equation}
    holds for all $i\in [1..m]$ and $t\ge 0$. Consider an arbitrary fixed iteration \(t\ge 0\). We distinguish two cases. For $i\in [1..m]$ with $\tau_i\ge t$, 
    we have \begin{equation}
    \begin{aligned}
\Pr&\left[S'_{i,t}>a\mid \mathcal{F}_t\right]=\Pr\left[S'_{i,t}>a\mid S_{i,t}\right]\\&=\Pr[S'_{i,t}\ge a\mid S_{i,t}] \cdot \Pr[S'_{i,t}>a\mid S'_{i,t}\ge a,S_{i,t}] \\
&\le p\Pr[S'_{i,t}\ge a\mid S_{i,t}]=p\Pr[S'_{i,t}\ge a\mid \mathcal{F}_t].
\end{aligned}
    \label{eq:p-can-estimate}
    \end{equation}
    where the first and last equalities follow from the second condition, and the inequality follows from the fifth condition, since the fourth condition ensures $S_{i,t}<a$ when $\tau_i\ge t$. By the definition of $Z_{i,t}$ and~\eqref{eq:p-can-estimate}, we obtain 
    \[
    \begin{aligned}
E[Z_{i,t+1}\mid\mathcal F_t]&= p\Pr[\tau_i\ge t+1\mid\mathcal F_t] + \Pr[\{\tau_i< t+1\}\cap B_i\mid\mathcal F_t] \\
&=p\Pr[S'_{i,t}<a\mid\mathcal F_t]+\Pr[S'_{i,t}>a\mid\mathcal F_t] \\
&\le p\Pr[S'_{i,t}<a\mid\mathcal F_t]+p\Pr[S'_{i,t}\ge a\mid\mathcal F_t] =p=Z_{i,t}.
\end{aligned}
    \]
    For $i\in [1..m]$ with $\tau_i<t$, we have \(Z_{i,t+1}=Z_{i,t}=\mathbf 1_{B_i}\) and thus $E[Z_{i,t+1}\mid \mathcal{F}_t]=E\left[Z_{i,t}\mid \mathcal{F}_t\right]= Z_{i,t}$ as $Z_{i,t}$ is $\mathcal F_t$-measurable. Then this claim is proved. Let \[M_t=\prod_{i=1}^{m}Z_{i,t}.\] We easily know that $M_t$ is $\mathcal F_t$-measurable and
    $E[|M_t|]=E[M_t]\le1<\infty$ as $0\le M_t\le1$ holds for all $t\ge0$. Moreover, we have \[
    \begin{aligned}
    E[M_{t+1}\mid\mathcal F_t]=E\left[\prod_{i=1}^{m}Z_{i,t+1}\middle |\mathcal F_t\right]=\prod_{i=1}^{m}
    E[Z_{i,t+1}\mid\mathcal F_t]\le\prod_{i=1}^{m}Z_{i,t}
    =M_t, 
    \end{aligned}
    \]
where the second equality follows from the conditional independence of the candidate states
given $\mathcal F_t$, since each $Z_{i,t+1}$ is either $\mathcal F_t$-measurable or determined
by $S'_{i,t}$, and the inequality follows from~\eqref{eq:Z-property}. 
Thus \((M_t)_{t\ge0}\) is a non-negative supermartingale. Noting that $Z_{i,0}=p$ and $M_0=p^m$ as $\tau_i\ge 0$, we have $E\left[M_{t}\right]\le E\left[M_0\right]=p^m$. 
    Since the fourth condition implies that $\tau_i<\infty$ almost surely, we know that $\lim_{t\to\infty}M_t=\prod_{i=1}^{m}\mathbf 1_{B_i}$ almost surely. Therefore, we obtain 
\[
\begin{aligned}
\Pr\left[\bigcap_{i=1}^{m}B_i\right]&=E\left[\prod_{i=1}^{m}\mathbf 1_{B_i}\right]
=E\left[\lim_{t\to\infty} M_t\right]=\lim_{t\to\infty}E[M_t]\le E[M_0]=p^m, 
\end{aligned}
\]
where the third equality follows from Bounded Convergence Theorem since $0\le M_t\le 1$ holds for all $t\ge 0$.}
\end{proof}

Conditioned on the initialization event established in Lemma~\ref{lem:tch-good-init}, we use
the joint probability upper bound in Lemma~\ref{lem:overshoot-pro} to obtain the following lemma on the probability that $P$ is an additive $\varepsilon$-approximation.

\begin{lemma}
\label{lem:tch-high-prob-cover}
Let \(n\ge 72\), \(n'=n/2\), \(C>6\) and \(H\ge C\sqrt n\ln n\). Consider using the MOEA/D with the Tchebycheff decomposition and \(H+1\) subproblems to maximize \(\LF_\varepsilon'\).
Let \(\mathcal G\), \(b=\lceil\sqrt{n}\rceil\), \(\ell = \lceil(a+2)\max\{1,n'/H\}\rceil\), and \(a=2\) be defined as in Lemma~\ref{lem:tch-good-init}. We say the \(i\)-th subproblem has witnessed a successful crossing if \(x_i\) with \(|x_i'|_1<L_i\) generates an offspring \(y\) with \(|y'|_1\ge L_i\) or if \(x_i\) with \(|x_i'|_1>R_i\) generates an offspring \(y\) with \(|y'|_1\le R_i\). Let \(T\) denote the first time when the \(0\)-th subproblem has its solution \(x_0\) satisfying \(|x_0'|_1=0\), the \(H\)-th subproblem has its solution \(x_H\) satisfying \(|x'_H|_1=n'\), and all subproblems whose initial solutions satisfy \(|x_i'|_1<L_i\) or \(|x_i'|_1>R_i\) have witnessed the successful crossing at least once. Assume that $T$ is finite almost surely (with probability 1). Conditioned on \(\mathcal G\), from iteration \(T\) onward, \(P\) is an additive \(\varepsilon\)-approximation %
with probability at least \[1- 2\left(\frac{4}{C^2\ln^2n} + \frac{1}{4}n^{1-\frac{1}{6}C}+\frac74 n^{-\frac 12}  + \frac{25}{n}\right). \]
\end{lemma}

\begin{proof}
Let \(A_j, j\in [0..n']\) be the event that \(P\) contains no solution \(x\) with \(|x'|_1=j\) at iteration \(T\). Note that once \(P\) is an additive \(\varepsilon\)-approximation at some iteration, it will be an \(\varepsilon\)-approximation in all future iterations (from Lemma~\ref{lem:external-non-archive}). Hence, we will estimate \(\Pr\left[\bigcap_{j=0}^{n'}\overline{A_j}\mid \mathcal G\right] =1-\Pr\left[\bigcup_{j=0}^{n'}A_j\mid \mathcal G\right] \) to prove this lemma.

Before estimating the probability, we now calculate \(\ell^2\), which will be used later. \begin{equation}
\begin{aligned}
\ell^2&=\left(\left\lceil 4\max\left\{1,\frac{n'}H\right\} \right\rceil\right)^2
=\left(\left\lceil4\max\left\{1,\frac{n}{2H}\right\}\right\rceil\right)^2\\&\le \left(4\max\left\{1,\frac{n}{2H}\right\}+1\right)^2\le \left(4\left(\frac {n}{2H} + 1\right)+1\right)^2
\\&\le \left(5+\frac{2\sqrt n}{C\ln n}\right)^2 \le 50+\frac{8n}{C^2\ln^2n},
\end{aligned}
\label{eq:l-estimate}
\end{equation}
where the third inequality uses \(H\ge C\sqrt n\ln n\) and the last inequality uses \((u+v)^2\le 2u^2+2v^2\) for \(u, v\in \mathbb R\).

Now we are back to the probability estimation. For \(j=0\) or \(j=n'\), by the definition of \(T\), we know that \(\Pr[A_0\mid\mathcal G]=\Pr\left[A_{n'}\mid\mathcal G\right]=0\). In the following, we will estimate \(\Pr\left[\bigcup_{j=1}^{\ell-1} A_j\mid\mathcal G\right]\), \(\Pr\left[\bigcup_{j=\ell}^{\lfloor n'/2\rfloor} A_j\mid\mathcal G\right]\), and \(\Pr\left[\bigcup_{j=\lfloor n'/2\rfloor+1}^{n'-1} A_j\mid\mathcal G\right]\) separately.

For any \(j\in [1..\ell-1]\), we pessimistically consider the \(0\)-th subproblem missing the solution \(x\) with \(|x'|_1=j\), to estimate \(\Pr\left[A_j\mid\mathcal G\right]\). Since \(0 \in G_{\ell-1}^{\downarrow}\) (as \(\mathcal{G}\) holds), we know that \(0\)-th subproblem starts from \(|x_0'|_1>\ell-1\ge j\). By the definition of \(T\), we know that it reaches a solution satisfying \(|x_0'|_1=0\) within \(T\) iterations. Since minimizing \(h_{\lambda_0}\) is equivalent to maximizing \(\LF'_{\varepsilon,2}\), from Lemma~\ref{lem:LF-1-2-monotonicity}, we know that \(|x'_0|_1\) is non-increasing. Hence, there exists and only exists \(t'\le T\) such that at \(t'\)-th iteration, \(x_0\) with \(|x_0'|_1>j\) generates an offspring \(y_0\) satisfying \(|y_0'|_1\le j\). Hence, \[
\begin{aligned}
   \Pr\left[A_j\mid \mathcal G\right]&\le \max_{x_0:|x_0'|_1>j}\Pr\left[|y_0'|_1\le j-1\mid |y_0'|_1\le j\right] \\&\le \max_{x_0:|x_0'|_1>j}\frac{j}{(|x_0'|_1-j+1)(n-1)} \le \frac{j}{2(n-1)},
\end{aligned}
\]
where the second inequality uses Lemma~\ref{lem:one-trajectory-hit-pro} and the last inequality uses \(|x_0'|_1\in \mathbb N\) and \(|x_0'|_1>j\). Therefore, \begin{equation}
\begin{aligned}
    \Pr&\left[\bigcup_{j=1}^{\ell-1}A_j\middle | \mathcal G\right]\le \sum_{j=1}^{\ell-1}\Pr\left[A_j\mid \mathcal G\right]\le \sum_{j=1}^{\ell-1}\frac{j}{2(n-1)}= \frac{\ell(\ell-1)}{4(n-1)}\\&\le \frac{\ell^2}{4(n-1)}\le
\frac{50+\frac{8n}{C^2\ln^2n}}{4(n-1)}\le \frac{50+\frac{8n}{C^2\ln^2n}}{2n}=\frac{25}{n}+\frac{4}{C^2\ln^2n},
\end{aligned}
\label{eq:A-j-l-estimate}
\end{equation}
where the fourth inequality follows from~\eqref{eq:l-estimate} and the last inequality uses \(2(n-1)\ge n\) for \(n\ge 72\).

For any \(j\in [\ell, n'/2]\cap \mathbb N\), we pessimistically consider no subproblem in \(G_{j}^{\downarrow}\) ever generates an offspring \(y\) with \(|y'|_1=j\), to estimate \(\Pr\left[A_j\mid \mathcal{G}\right]\). For \(i\in G_{j}^{\downarrow}\) and \(t\ge 0\), let \(x_i(t)\) be the solution of \(i\)-th subproblem and \(y_i(t)\) be an offspring generated from \(x_i(t)\) in the \(t\)-th iteration. Let \(S_{i,t}=n'-|x_i(t)'|_1\), \(S'_{i,t}=n'-|y_i(t)'|_1\), \(a_j=n'-j\), and let \(\tau_i=\inf\{t\ge 0:S'_{i,t}\ge a_j\}\). Let \(B_i=\{S'_{i,\tau_i}> a_j\}\). Since \(A_{j}\subseteq \bigcap_{i\in G_{j}^{\downarrow}}\{|y_i(\tau_i)'|_1<j\}=\bigcap_{i\in G_{j}^{\downarrow}}B_i\), we know that \(\Pr\left[A_j\mid \mathcal G\right]\le \Pr\left[\bigcap_{i\in G_{j}^{\downarrow}}B_i\mid \mathcal G\right]\). Now we will use Lemma~\ref{lem:overshoot-pro} to estimate the above probability. For condition~(i) of Lemma~\ref{lem:overshoot-pro}, by the definition of \(G_{j}^{\downarrow}\), we know that \(S_{i,0}=n'-|x_i(0)'|_1<n'-j=a_j\) for \(|x_i(0)'|>j\) as \(\mathcal{G}\) holds. Since we set the neighborhood size of \(1\), from Steps~\ref{line:for-subproblem}-~\ref{line:end-for}, we easily see that conditions~(ii) and~(iii) hold. For the condition~(iv),  by the definition of $T$ and our assumption that $T$ is finite almost surely, we know that \(S'_{i,t}\ge a_j\) will be generated at some finite iteration \(t\le T\) almost surely. Thus the condition~(iv) holds. Since for any \(s<a_j=n'-j\), \[
\begin{aligned}
    \max_{s<a_j}&\Pr\left[S'_{i,t}>a_j\mid S'_{i,t}\ge a_j, S_{i,t}= s\right]\\&= \max_{s<n'-j}\Pr\left[|y_i(t)'|_1<j\mid |y_i(t)'|_1\le j, |x_i(t)'|_1= n'-s\right]\\&\le
    \max_{s<n'-j}\frac{j}{(n'-s-j+1)(n-1)} \le \frac{j}{2(n-1)},
\end{aligned}
\]
where the first inequality follows from Lemma~\ref{lem:one-trajectory-hit-pro} and the second inequality uses \(n'-s-j\ge 1\) for \(s<n'-j\) and \(s\in \mathbb{N}\), we know that the condition~(v) holds as well. Hence, from Lemma~\ref{lem:overshoot-pro}, we know that for any \(j\in [\ell, n'/2]\cap \mathbb{N}\), \[
\Pr\left[A_j\mid \mathcal G\right]\le \Pr\left[\bigcap_{i\in G_{j}^{\downarrow}}B_i\middle|\  \mathcal G\right]\le \left(\frac{j}{2(n-1)}\right)^{|G_j^{\downarrow}|}.
\]
Since
\begin{equation*}
\begin{aligned}
    \Pr&\left[\bigcup_{j=\ell}^{\lceil\sqrt{n}\rceil} A_j\middle | \mathcal G\right]\le \sum_{j=\ell}^{\lceil\sqrt{n}\rceil}\Pr\left[ A_j\mid \mathcal G\right]
    \le \sum_{j=\ell}^{\lceil\sqrt{n}\rceil}\left(\frac{j}{2(n-1)}\right)^{|G_j^{\downarrow}|}\\&\le \sum_{j=\ell}^{\lceil\sqrt{n}\rceil}\left(\frac{j}{2(n-1)}\right)^{2}\le \sum_{j=1}^{\lceil\sqrt{n}\rceil}\left(\frac{j}{2(n-1)}\right)^{2}\\ &= \frac{\frac{1}{6}\lceil\sqrt n\rceil\left(\lceil\sqrt n\rceil+1\right)\left(2\lceil\sqrt n\rceil+1\right)}{4(n-1)^2} \\&\le \frac{\frac{1}{6}\cdot\frac{3}{2}\sqrt n\cdot {2}\sqrt{n}\cdot \frac{7}{2}\sqrt n}{4(n-1)^2} = \frac {7n^{\frac 32}}{16(n-1)^2} \le \frac {7n^{\frac 32}}{4n^2} = \frac74 n^{-\frac 12},
\end{aligned}
\label{eq:j-bound-2}
\end{equation*}
where the third inequality uses \(|G_j^{\downarrow}|\ge 2\) for \(j\in [\ell, \lceil\sqrt n\rceil]\) as \(\mathcal G\) holds, the fifth inequality uses \(\lceil\sqrt n\rceil \le \sqrt{n}+1\le \frac 32 \sqrt n\), \(\lceil\sqrt n\rceil+1 \le \sqrt{n}+2\le 2 \sqrt n\), \(2\lceil\sqrt n\rceil+1 \le 2\sqrt{n}+3\le \frac 72\sqrt n\) for \(n\ge 72>4\), and the last inequality uses \(2(n-1)\ge n\) for \(n\ge 72>2\), and \begin{equation*}
   \begin{aligned}
    \Pr&\left[\bigcup_{j=\lceil\sqrt{n}\rceil+1}^{\lfloor n'/2\rfloor}A_j\middle|\  \mathcal G\right]\le \sum_{j=\lceil\sqrt{n}\rceil+1}^{\lfloor n'/2\rfloor}\left(\frac{j}{2(n-1)}\right)^{|G_j^{\downarrow}|}\le \sum_{j=\lceil\sqrt{n}\rceil+1}^{\lfloor n'/2\rfloor}\left(\frac{j}{2(n-1)}\right)^{\frac{C\sqrt n \ln n\cdot \lceil \sqrt n \rceil}{8n}} \\&\le\sum_{j=\lceil\sqrt{n}\rceil+1}^{\lfloor n'/2\rfloor}\left(\frac{\frac n4}{2(n-1)}\right)^{\frac{C\sqrt n \ln n\cdot \lceil \sqrt n \rceil}{8n}}\le \sum_{j=1}^{\lfloor n'/2\rfloor}\left(\frac{\frac n4}{2(n-1)}\right)^{\frac{C\sqrt n \ln n\cdot \sqrt n}{8n}}\\&= \left\lfloor \frac{n}{4}\right\rfloor\left(\frac{n}{8(n-1)}\right)^{\frac{C}{8}\ln n}\le \frac{n}{4}\left(\frac{1}{4}\right)^{\frac{C}{8}\ln n} =\frac{n}{4}\exp\left(-\ln4\cdot\frac{C}{8}\ln n\right)\\&\le \frac{n}{4}\exp\left(-\frac {4}{3}\cdot\frac{C}{8}\ln n\right)= \frac{1}{4}n^{1-\frac {1}{6}C},
\end{aligned}
\label{eq:j-bound-3}
\end{equation*}
where the second inequality uses \(|G_j^{\downarrow}|\ge \frac{H\cdot \lceil \sqrt n \rceil}{8n}\) for \(j\in [\lceil \sqrt n\rceil, n'/2]\cap \mathbb N\) as \(\mathcal G\) holds and \(H\ge C\sqrt n\ln n\), the third inequality uses \(j\le \frac{n'}{2}\le \frac{n}{4}\), and the fifth inequality uses from \(2(n-1)\ge n\) for \(n\ge 72>2\), we have
\begin{equation}
\begin{aligned}
    \Pr\left[\bigcup_{j=\ell}^{\lfloor n'/2\rfloor}A_j\middle |\ \mathcal G\right]&\le \Pr\left[\bigcup_{j=\ell}^{\lceil \sqrt n \rceil}A_j\middle|\ \mathcal G\right] + \Pr\left[\bigcup_{j=\lceil\sqrt n \rceil+1}^{\lfloor n'/2\rfloor}A_j\middle|\ \mathcal G\right]
    \\&\le \frac74 n^{-\frac 12}+\frac{1}{4}n^{1-\frac {1}{6}C}.
\end{aligned}
\label{eq:left-A-j}
\end{equation}

Analogously, we obtain \[
\Pr\left[\bigcup_{j=\lfloor n'/2\rfloor+1}^{n'-\lceil\sqrt n\rceil-1}A_j\,\middle|\, \mathcal G
\right]\le \frac14 n^{1-\frac 16 C}, \quad
\Pr\left[
\bigcup_{j=n'-\lceil\sqrt n\rceil}^{n'-\ell}A_j
\,\middle|\,\mathcal G
\right]\le \frac74 n^{-\frac 12},
\]
\[
\Pr\left[
\bigcup_{j=n'-\ell+1}^{n'-1}A_j
\,\middle|\,\mathcal G
\right]
\le\frac{25}{n}+\frac{4}{C^2\ln^2 n},
\]
and thus
\begin{equation}
\begin{aligned}
\Pr\left[
\bigcup_{\lfloor n'/2\rfloor<j<n'}A_j
\,\middle|\,\mathcal G
\right]
\le
\frac{25}{n}
+\frac{4}{C^2\ln^2 n}
+\frac74 n^{-\frac 12}
+\frac14 n^{1-\frac 16 C}.
\end{aligned}
\label{eq:right-A-j}
\end{equation}

With~\eqref{eq:A-j-l-estimate}, ~\eqref{eq:left-A-j} and~\eqref{eq:right-A-j}, we have \begin{equation*}
\begin{aligned}
\Pr\left[
\bigcup_{j=0}^{n'}A_j
\,\middle|\,\mathcal G
\right] &\le \Pr[A_0\mid\mathcal G]+\Pr\left[
\bigcup_{j=1}^{\ell-1}A_j
\,\middle|\,\mathcal G
\right]+\Pr\left[
\bigcup_{j=\ell}^{\lfloor n'/2\rfloor}A_j
\,\middle|\,\mathcal G
\right]\\ &\quad +\Pr\left[
\bigcup_{j=\lfloor n'/2\rfloor+1}^{n'-1}A_j
\,\middle|\,\mathcal G
\right]+ \Pr[A_{n'}\mid\mathcal G]
\\
&\le 2\left(\frac{25}{n}
+\frac{4}{C^2\ln^2 n}
+\frac74 n^{-\frac 12}
+\frac14 n^{1-\frac 16 C}\right),
\end{aligned}
\end{equation*}
where the first equality uses \(\Pr[A_0\mid\mathcal G]=\Pr\left[A_{n'}\mid\mathcal G\right]=0\) as we discussed before.
Thus \begin{equation*}
\begin{split}
     \Pr\left[\bigcap_{j=0}^{n'}\overline{A_j}\middle |\  \mathcal G\right]& = 1-\Pr\left[\bigcup_{j=0}^{n'}A_j\middle|\  \mathcal G\right]\\&\ge 1- 2\left(\frac{25}{n}
+\frac{4}{C^2\ln^2 n}
+\frac74 n^{-\frac 12}
+\frac14 n^{1-\frac 16 C}\right). \qedhere
\end{split}
\end{equation*}
\end{proof}

We next derive an upper bound on the expected value of $T$ through two auxiliary results. The following lemma bounds the expected number of iterations until the 0-th and $H$-th subproblems reach their respective optima. \jl{The key observation is that the 0-th and $H$-th subproblems maximize $LF'_{\varepsilon,2}$ and $LF'_{\varepsilon,1}$, respectively. The monotone trend w.r.t. $|x'|_1$ of these two objective functions established in Lemma~\ref{lem:LF-1-2-monotonicity} ensures that offspring with improved values of $|x'|_1$ in the desired direction are always accepted. By estimating the probability of generating such offspring via standard bitwise mutation, we bound the expected time for both subproblems to reach their respective optima.}

\begin{lemma}
\label{lem:tch-ideal-point}
Let \(n'=n/2\). Consider using MOEA/D with the Tchebycheff decomposition
and \(H+1\) subproblems to maximize \(\LF'_\varepsilon\). Let \(T''\) be the first time  when the \(0\)-th subproblem has its solution \(x_0\) satisfying \(|x_0'|_1=0\) and the \(H\)-th subproblem has its solution \(x_H\) satisfying \(|x_H'|_1=n'\). Then \[E[T'']\le 2en(1+\ln n').\]
\end{lemma}

\begin{proof}
We first show that the \(0\)-th subproblem first has its solution \(x_0\) satisfying \(|x_0'|_1=0\) within \(en(1+\ln n')\) expected iterations. We note that the \(0\)-th subproblem is to minimize
\begin{equation}
\begin{aligned}
h_{\lambda_0}(x)
&=\max\left\{0,\left|z_2^*-LF'_{\varepsilon,2}(x)\right|\right\}=\left|z_2^*-LF'_{\varepsilon,2}(x)\right|\\
&=z_2^*-LF'_{\varepsilon,2}(x),
\end{aligned}
\label{eq:0-th-tech-subproblem}
\end{equation}
where the last equality uses the fact that \(z^*\) is updated before \(x_0\) is updated in each iteration in Algorithm~\ref{alg:moead}.

For any iteration, let \(y\) be the offspring generated from \(x_0\). If \(|y'|_1<|x'_0|_1\), then from Lemma~\ref{lem:LF-1-2-monotonicity}, we know \(LF'_{\varepsilon,2}(y)>LF'_{\varepsilon,2}(x_0)\). Thus, with~\eqref{eq:0-th-tech-subproblem}, we have \[
h_{\lambda_0}(y)
=z_2^*-LF'_{\varepsilon,2}(y)
<z_2^*-LF'_{\varepsilon,2}(x_0)
=h_{\lambda_0}(x_0).
\]
Hence, \(y\) will replace \(x_0\) and the value of \(|x_0'|_1\) will decrease by at least once. Similarly, if \(|y'|_1>|x'_0|_1\), then we have \[
h_{\lambda_0}(y)
=z_2^*-LF'_{\varepsilon,2}(y)
>z_2^*-LF'_{\varepsilon,2}(x_0)
=h_{\lambda_0}(x_0),
\]
and thus \(y\) will not replace \(x_0\), and \(|x_0'|_1\) will not change. If \(|y'|_1=|x'_0|_1\), whether \(y\) replaces \(x_0\) or not, \(|x'_0|_1\) remains unchanged. In summary, \(|x'_0|_1\) is non-increasing throughout the iterations, and it strictly decreases if and only if its offspring \(y\) has \(|y'|_1<|x_0'|_1\). Therefore, noticing \[
\Pr\left[|y'|_1<|x_0'|_1\mid |x_0'|_1=j\right]\ge \frac{j}{n}\left(1-\frac1n\right)^{n-1}
\ge\frac{j}{en},
\]
we know that the expected iterations until the \(0\)-th subproblems reaches \(|x'_0|_1=0\) is at most\[
\sum_{j=1}^{n'}\frac{en}{j}\le en(1+\ln n').
\]

Analogously, we know that within \(en(1+\ln n')\) expected iterations the \(H\)-th subproblem first has its solution \(x_H\) satisfying \(|x_H'|_1=n'\). Thus this lemma is proved.
\end{proof}

\jl{To bound $T$ in Lemma~\ref{lem:tch-high-prob-cover}, we also need to estimate the expected number of iterations until all subproblems whose initial solutions satisfy $|x'_i|_1<L_i$ or $|x'_i|_1>R_i$ witness successful crossing at least once. Since the monotone trend w.r.t. $|x'|_1$ established in Lemma~\ref{lem:tch-acc} only holds after $z^*$ stabilizes, we cannot directly analyze the evolution of these subproblems before stabilization using this property. However, this difficulty can be easily overcome. We note that the reference point reaches its final value $z^*=(n\varepsilon,n\varepsilon)$ and remains unchanged thereafter once the $0$-th and $H$-th subproblems reach their respective optima. We divide the subproblems under consideration into two groups. For those that have already witnessed successful crossing at least once by the time $z^*$ stabilizes, we need not consider their subsequent behavior. For the remaining subproblems, Lemma~\ref{lem:tch-acc} ensures that offspring whose values of $|x'|_1$ move towards the corresponding thresholds are always accepted after $z^*$ stabilizes. By estimating the probability of making such progress via standard bitwise mutation and applying drift analysis, the following lemma gives an upper bound on the additional expected number of iterations required for all remaining subproblems to witness the successful crossing at least once.}

\begin{lemma}
\label{lem:successful-crossing-hit-time}
Consider using the MOEA/D with the Tchebycheff decomposition and \(H+1\) subproblems to maximize \(\LF_\varepsilon'\). Let \(L_i\) and \(R_i\) be defined as in Lemma~\ref{lem:tch-acc}.
Assume that at some iteration \(t_0\), \(z^*=(n\varepsilon, n\varepsilon)\). Let \(I_w=\{i\in[0..H]\mid|x'_i|_1\in [0..L_i-1]\cup[R_i+1..n'], t=t_0\}\). Starting from this iteration, let \(T'''\) be the additional number of iteration for the first time when all subproblems in \(I_w\) have witnessed the successful crossing at least once. Then \[
E\left[T'''\right]\le en(1+\ln n'+\ln(H+1))+2.
\]
\end{lemma}

\begin{proof}
For ease of exposition, in the following we use \(x_i(t)\) to denote the solution for the \(i\)-th subproblem at the \(t\)-th iteration (before generating the offspring). Let \(I^-=\{i\in[0..H]\mid |x_i'(t_0)|_1<L_i\}\) and \(I^+=\{i\in[0..H]\mid |x_i'(t_0)|_1>R_i\}\). Then \(I^-\cup I^+=I_w\subseteq[0..H]\), and \(I^-\cap I^+=\emptyset\) as \(L_i < R_i\) for \(i\in[0..H]\). Thus \(|I^-|+|I^+|\le H+1\).

We first consider the subproblems in \(I^-\). Let \(\tau_i=\inf\{\tau\ge 0\mid |x_i'(t_0+\tau)|_1\ge L_i\}, i\in I^-\). Let
\[
D_t=\begin{cases}
L_i-|x_i'(t)|_1, & t\in[t_0..t_0+\tau_i),\\
0, & t\ge t_0+\tau_i.
\end{cases}\]
Starting from some iteration \(t\) with some \(|x_i'(t)|_1<L_i, i\in I^-\), if its offspring \(y\) has \(|y'|_1\ge L_i\), a successful crossing is already witnessed, otherwise, from Lemma~\ref{lem:tch-acc} we know that if \(y\) survives, we must have \(|y'|_1\ge |x'(t)|_1\), and thus \(|x'(t+1)|_1\ge |x'(t)|_1\). Then if \(t\in[t_0..t_0+\tau_i)\), we have (before a successful crossing)\[
\begin{aligned}
    E\left[D_t-D_{t+1}\mid D_t\right]&=E\left[\left(L_i-|x_i'(t)|_1\right)-\left(L_i-|x_i'(t+1)|_1\right)\middle| D_t\right]\\&=E\left[|x_i'(t+1)|_1-|x_i'(t)|_1\mid D_t\right]\\&\ge 1\cdot\Pr\left[|x_i'(t+1)|_1-|x_i'(t)|_1=1\mid D_t\right]\\&\ge \frac{n'-|x_i'(t)|_1}{n}\left(1-\frac 1n\right)^{n-1}\ge \frac{D_t}{en},
\end{aligned}
\]
where the first inequality uses that \(|x'_i(t+1)|_1\ge|x'_i(t)|_1\) always holds before a successful crossing as we discussed before. Noticing that \(D_{t_0}=L_i-|x_i'(t_0)|_1 \le L_i \le n'\) and \(D_t\ge 1\) when \(t\in[t_0..t_0+\tau_i)\), the multiplicative drift theorem~\cite[Theorem~2.4.5]{Lengler20bookchapter} gives
\[
\Pr\left[\tau_i>\lceil en\left(r+\ln n'\right)\rceil\right]\le e^{-r},
\]
for any \(r\ge 0\). Then \[
\begin{aligned}
\Pr&\left[\max_{i\in I^-}\tau_i>
\lceil en\left(r+\ln n'\right)\rceil\right]\\
&= \Pr\left[\exists i\in I^-,\
\tau_i > \lceil en\left(r+\ln n'\right)\rceil\right]\\
&\le\sum_{i\in I^-}
\Pr\left[
\tau_i>\lceil en\left(r+\ln n'\right)\rceil
\right]\le |I^{-}|e^{-r}.
\end{aligned}
\]

Analogously, for the subproblems in \(I^+\), let \(\tau_i'=\inf\{\tau\ge 0\mid |x_i'(t_0+\tau)|_1\le R_i\}, i\in I^+\), and we have \[
\Pr\left[\max_{i\in I^+}\tau_i'>en\left(r+\ln n'\right)\right] \le |I^+|e^{-r}.
\]

Recalling the definition of \(T'''\), we know \(T'''\le \max\{\max_{i\in I^-} \tau_i, \max_{i\in I^+}\tau_i'\}\). Hence,
\begin{equation}
\begin{aligned}
    \Pr&\left[T'''>\lceil en\left(r+\ln n'\right)\rceil\right] \\
    &\le \Pr\left[\max\{\max_{i\in I^-} \tau_i, \max_{i\in I^+}\tau_i'\}>\lceil en\left(r+\ln n'\right)\rceil\right] \\
    &\le \Pr\left[\max_{i\in I^-}\tau_i>\lceil en\left(r+\ln n'\right)\rceil\right]+ \Pr\left[\max_{i\in I^+}\tau_i'>\lceil en\left(r+\ln n'\right)\rceil\right] \\
    &\le \left(|I^-|+|I^+|\right)e^{-r}\le (H+1)e^{-r},
\end{aligned}
\label{eq:T-tail-bound}
\end{equation}
where the last inequality uses \(|I^-|+|I^+|\le H+1\) as we discussed before.
Let \(m=\lceil en(\ln n'+\ln(H+1))\rceil\). Then
\begin{equation*}
\begin{split}
{E}[T'''] &= \sum_{t=0}^{\infty}\Pr[T'''>t] = \sum_{t=0}^{m-1}\Pr[T'''>t]+ \sum_{t=m}^{\infty}\Pr[T'''>t] \\
&\le m+\sum_{t=m}^{\infty}(H+1)\exp\left(-\frac{t}{en}+\ln n'\right) \\
&\le en(\ln n'+\ln(H+1))+1 \\
&\quad+ (H+1)n' \exp\left( -\frac{m}{en} \right)\cdot\sum_{s=0}^{\infty}\exp\left(-\frac{s}{en}\right) \\
&\le en(\ln n'+\ln(H+1))+1 + \sum_{s=0}^{\infty}\exp\left(-\frac{s}{en}\right) \\
&= en(\ln n'+\ln(H+1))+1 + \frac{1}{1-e^{-1/(en)}} \\
&= en(\ln n'+\ln(H+1))+1 + 1+\frac{1}{e^{1/(en)}-1} \\
&\le en(\ln n'+\ln(H+1))+2+en \\
&= en(1+\ln n'+\ln(H+1))+2,
\end{split}
\end{equation*}
where the first inequality follows from~\eqref{eq:T-tail-bound} for \(r=\frac{t}{en}-\ln n'\) and the last equality uses \(e^x\ge x+1\). Then this lemma is proved.
\end{proof}

\jl{From Lemmas~\ref{lem:tch-ideal-point} and~\ref{lem:successful-crossing-hit-time}, we know that $T$ is almost surely finite and obtain an upper bound on its expected value. Conditional on the good initialization event described in Lemma~\ref{lem:tch-good-init}, Lemma~\ref{lem:tch-high-prob-cover} guarantees that, with high probability, $P$ is an additive $\varepsilon$-approximation of $\mathrm{LF}'_\varepsilon$ at time $T$.} Combining these results, we obtain the following runtime theorem for the MOEA/D with the Tchebycheff decomposition to achieve an additive $\varepsilon$-approximation of $\mathrm{LF}'_\varepsilon$.

\begin{theorem}
\label{thm:tch-runtime}
Let \(n\ge 72\), \(n'=n/2\), \(\alpha>1/2\), \(C>32\) and \(C\sqrt n\ln n\le H \le n^{\alpha}-1\). Consider using the MOEA/D with the Tchebycheff decomposition and \(H+1\) subproblems to maximize \(\LF_\varepsilon'\). Conditional on an event that happens with probability \(1-o(1)\), \(P\) is an additive \(\varepsilon\)-approximation
within \((H+1)\left(2en(1+\ln n')+en(1+\ln n'+\alpha \ln n)+2\right)\) expected function evaluations.
\end{theorem}

\begin{proof}
    Recall $T$, $T''$, and $T'''$ defined in Lemmas~\ref{lem:tch-high-prob-cover}, ~\ref{lem:tch-ideal-point}, and~\ref{lem:successful-crossing-hit-time}, respectively. From Lemma~\ref{lem:tch-ideal-point}, we know that $z^*=(n\eps, n\eps)$ at the finite iteration $T''$ almost surely. Noticing that $z^*$ remains unchanged thereafter and from Lemma~\ref{lem:successful-crossing-hit-time}, we have $T\le T''+T'''<\infty$ almost surely and thus
    \begin{equation}
    \begin{aligned}
        E[T]&\le E[T'']+E[T''']\\&\le 2en(1+\ln n')+en(1+\ln n'+\ln(H+1))+2\\
        &\le 2en(1+\ln n')+en(1+\ln n'+\alpha\ln n)+2,
    \end{aligned}
    \label{eq:T-estimate}
    \end{equation}
    where the second inequality follows from Lemma~\ref{lem:tch-ideal-point} and Lemma~\ref{lem:successful-crossing-hit-time} and the third inequality uses $H+1 \le n^{\alpha}$.

    Let $\mathcal A$ be the event that $P$ is an additive $\eps$-approximation
    from iteration $T$ onward. Then we have \begin{equation*}
    \begin{aligned}
    \Pr[\mathcal{A}] &= 1- \Pr[\overline{\mathcal{A}}]=1-\left(\Pr[\overline{\mathcal{A}}\mid\mathcal G]\Pr[\mathcal{G}] + \Pr[\overline{\mathcal{A}}\mid\overline{\mathcal G}]\Pr[\overline{\mathcal G}]\right)\\
    &\ge 1-\Pr[\overline{\mathcal{A}}\mid\mathcal G] - \Pr[\overline{\mathcal G}]\\
    &\ge 1- 2\left(\frac{4}{C^2\ln^2 n}
    +\frac14 n^{1-\frac 16 C}
    +\frac74 n^{-\frac 12}
    +\frac{25}{n}\right)\\&\quad-2(H+1)\exp\left(-\frac 1{16}n\right)
    -\frac 12n\exp\left(-\frac{H\lceil\sqrt n\rceil}{32n}\right)\\
    &\ge 1-2\left(\frac{4}{C^2\ln^2 n}
    +\frac14 n^{1-\frac 16 C}
    +\frac74 n^{-\frac 12}
    +\frac{25}{n}\right)\\&\quad-2n^{\alpha}\exp\left(-\frac 1{16}n\right)
    -\frac 12n\exp\left(-\frac{C\sqrt n\ln n\cdot\sqrt n}{32n}\right)\\
    &=1-2\left(\frac{4}{C^2\ln^2 n}
    +\frac14 n^{1-\frac 16 C}
    +\frac74 n^{-\frac 12}
    +\frac{25}{n}\right)\\&\quad-2n^{\alpha}\exp\left(-\frac 1{16}n\right)
    -\frac 12 n^{1-\frac 1 {32}C}=1-o(1).
    \end{aligned}
    \end{equation*}
    where the second inequality follows from Lemmas~\ref{lem:tch-good-init} and~\ref{lem:tch-high-prob-cover} and the third inequality uses $H+1\le n^\alpha$ and $H\ge C\sqrt n\ln n$.
    With~\eqref{eq:T-estimate} and the fact that $H+1$ function evaluations are conducted in each iterations, this theorem is proved.
\end{proof}

For the Tchebycheff decomposition, choosing $H=\Theta(\sqrt{n}\log n)$, Theorem~\ref{thm:tch-runtime} establishes that, conditional on an event occurring with probability $1-o(1)$, $P$ is an additive $\eps$-approximation within
$O(n^{3/2}\log^2 n)$ expected function evaluations. In comparison with
the $O(n^2\log n)$ approximation-time upper bounds for NSGA-II,
NSGA-III, SMS-EMOA, and SPEA2~\cite{LiZZD25}, this improves the proven runtime upper bound by a factor of $\Theta(\sqrt{n}/\log n)$.

We also note that, using the analysis framework developed above, we can further improve upon the existing runtime results. Taking \OMM as an example, by setting $L_i=\lfloor in/H\rfloor$ and $R_i=\lceil in/H\rceil$ for $i\in[0..H]$ in Lemma~\ref{lem:tch-acc}, we similarly obtain that, for $H=\Omega(\sqrt n\log n)\cap O(n^\alpha)$ for any constant $\alpha>1/2$, $P$ reaches full coverage of the Pareto front of \OMM within $O(Hn\log n)$ conditional expected function evaluations, with probability $1-o(1)$. Thus, when setting $H=\Theta(\sqrt n\log n)$, we obtain an expected runtime of $O(n^{3/2}\log^2 n)$ \jl{(conditional on a high-probability event)}, yielding a tighter bound than the $O(n^2\log n)$ bound in~\cite{LiZZZ16}.

\section{Matching Runtime Lower Bounds}
\label{sec:high-pro-lower-bound}
In the previous sections, we established the $O(Hn\log n)$ upper bounds for the \MOD to reach an additive $\eps$-approximation, under both the weighted-sum and
Tchebycheff decompositions. In this section, we will prove a matching lower bound (with high probability).

We begin with a general lemma concerning any iterative process equipped with standard bit-wise mutation and trivial replacement, encompassing our \MOD settings but stated in a broader form for potential use in future work. It shows that, for some constant $c>0$, within the first $\lfloor cn\ln n\rfloor$ iterations, the probability that the minimum, over the current individual and its offspring, of the number of ones in the first half of the string ever drops below $\tfrac12 n^{-3c/2}$ times the initial number of ones is $o(1)$ for $|(X^0)'|_1=\omega(n^{\frac 32 c}) \cap [0..n/2]$.

\begin{lemma}
\label{lem:early-large-drop-prefix}
Let \(n\ge 2\) be even and \(c>0\). Consider the following iterative
process on \(\{0,1\}^n\). The process starts from an initial bit string \(X^0\). In the \(t\)-th iteration, an offspring \(Y^t\), is generated from \(X^{t}\) via standard bitwise mutation. Let $(X^t)'$ and $(Y^t)'$ be the first half of $X^t$ and $Y^t$ respectively. Then for the \emph{trivial replacement} (that is, for any acceptance criterion, \(X^{t+1} = Y^t\) if \(Y^t\) is accepted, and \(X^{t+1} = X^t \) otherwise), we have
\begin{align*}
\Pr&{}\left[
\exists t< \lfloor cn\ln n\rfloor,\min\{|(X^t)'|_1,|(Y^t)'|_1\}\le \tfrac{1}{2}|(X^0)'|_1n^{-\frac32c}
\right] \\
&{}\le\exp\left(
-\tfrac{1}{8}|(X^0)'|_1n^{-\frac32c}
\right).
\end{align*}
\end{lemma}

\begin{proof}
For \(X^0 = \left(X_1^0, X_2^0, \dots, X_n^0\right)\), let
\(S=\{i\in[1..n/2]\mid X_i^0=1\}\). Then
\(|S| = |(X^0)'|_1\). For \(i\in S\), let \(I_i\) be the indicator variable for the event that bit position \(i\) is never flipped in any of the first \(\lfloor cn\ln n\rfloor\) standard bitwise mutations. Then we have
\[
\Pr[I_i=1]=\left(1-\frac1n\right)^{\lfloor cn\ln n\rfloor}.
\]
Let \(U=\sum_{i\in S}I_i\). Then
\[
\begin{aligned}
{E}[U]
&=\sum_{i\in S}{E}[I_i]
=|S|\left(1-\frac1n\right)^{\lfloor cn\ln n\rfloor}
=|(X^0)'|_1\exp\left(\lfloor cn\ln n\rfloor\ln\left(1-\frac1n\right)\right)\\
&\ge
|(X^0)'|_1\exp\left(-\tfrac32 c\ln n\right)
=|(X^0)'|_1n^{-\frac32 c},
\end{aligned}
\]
where the inequality uses \(\ln (1-\frac 1n) \ge -\frac{3}{2n}\) for \(n\ge 2\).
Since \(I_i, i\in S\) are mutually independent, the multiplicative Chernoff bound~\cite[Theorem~1.10.5]{Doerr20probtools} gives
\[
\begin{aligned}
\Pr\left[
U\le \tfrac {1}{2}|(X^0)'|_1{n^{-\frac32 c}}
\right]
&\le
\Pr\left[
U\le \tfrac12E[U]
\right]
\le
\exp\left(-\tfrac{(1/2)^2}{2}E[U]\right)\\
&=
\exp\left(-\tfrac{1}{8}E[U]\right)
\le
\exp\left(-\tfrac{1}{8}|(X^0)'|_1n^{-\frac32 c}\right).
\end{aligned}
\]

By the definition of \(U\), we easily know that \(U\) calculates the number of bit positions in \(S\) where \(X^t\) and \(Y^t\) have the bit value of \(1\) for all \(t< \lfloor cn\ln n\rfloor\). Hence, \(|(X^t)'|_1\ge U\) and \(|(Y^t)'|_1\ge U\) hold for all \(t<\lfloor cn\ln n\rfloor\). Consequently,
\begin{equation*}
\begin{split}
&\Pr\left[
\exists t< \lfloor cn\ln n\rfloor,\min \{|(X^t)'|_1,|(Y^t)'|_1\}\le \tfrac{1}{2}|(X^0)'|_1n^{-\frac32 c}
\right]\\
&\le
\Pr\left[
U\le \tfrac{1}{2}|(X^0)'|_1n^{-\frac32 c}
\right]
\le
\exp\left(-\tfrac{1}{8}|(X^0)'|_1n^{-\frac32 c}\right). \qedhere
\end{split}
\end{equation*}
\end{proof}

The preceding lemma characterizes the deviation of the number of ones in the first half of the current individual and its offspring from that of the initial individual. The following lemma establishes that, with $1-o(1)$ probability, the initial individual falls into the typical range with respect to its number of ones. The proof relies primarily on Chernoff bound and a union bound.

\begin{lemma}
\label{lem:low-good-init}
Let \(n'=n/2\). Let \(x_i\) be the initial solution of the \(i\)-th subproblem w.r.t. the MOEA/D. Then
\[\Pr\left[\forall i\in[0..H],|x_i'|_1> \tfrac {1}3n'\right]
\ge 1- (H+1)\exp\left(-\tfrac{1}{72}{n}\right).\]
\end{lemma}

\begin{proof}
For any \( i\in[0..H]\), we have \(|x_i'|_1\sim \operatorname{Bin}\left({n'},1/2\right).\) Hence, \(E\left[|x_i'|_1\right]={n'}/2.\)
By the multiplicative Chernoff bound~\cite[Theorem~1.10.5]{Doerr20probtools}, we know
\[
\begin{aligned}
    \Pr\left[|x_i'|_1\le \tfrac {1}3n'\right] &=
\Pr\left[|x_i'|_1\le \tfrac23E[|x_i'|_1]\right] \le
\exp\left(
-\tfrac{(1/3)^2}{2}E[|x_i'|_1]
\right)\\&=\exp\left(-\tfrac{1}{36}{n'}\right) = \exp\left(-\tfrac{1}{72}{n}\right).
\end{aligned}
\]
Therefore, the union bound~\cite[Lemma~1.5.1]{Doerr20probtools} over all \(H+1\) subproblems gives,
\begin{equation*}
\begin{split}
&\Pr\left[\bigcap _{i=0}^{H} \left\{|x_i'|_1> \tfrac {1}3n'\right\}\right]
=1-\Pr\left[\bigcup_{i=0}^{H}\left\{|x_i'|_1\le \tfrac {1}3n'\right\}\right]\\
&\ge 1-\sum_{i=0}^{H}\Pr\left[|x_i'|_1\le \tfrac {1}3n'\right]
\ge
1-(H+1)\exp\left(-\tfrac{1}{72}n\right). \qedhere
\end{split}
\end{equation*}
\end{proof}

Lemma~\ref{lem:low-good-init} ensures that, with high probability, the initial solution of every subproblem satisfies $|x_i'|_1=\Theta(n)$. Starting from this initialization, Lemma~\ref{lem:early-large-drop-prefix} further shows that, for each subproblem, within the first $\lfloor cn\ln n\rfloor$ iterations, every generated offspring $y$ have $|y'|_1=n^{\Omega(1)}$ with high probability. Applying a union bound over all subproblems, we obtain that, with high probability, all offspring solutions generated in the algorithm have $|y'|_1=n^{\Omega(1)}$. Consequently, with high probability, $P$ never contains the solution $0^{n/2}*$ (for any $*\in\{0,1\}^{n/2}$). From Lemma~\ref{lem:approx-condition}, such a $P$ cannot reach an additive $\eps$-approximation. This yields the following lower bound result.

\begin{theorem}
\label{theo:ws-tch-lower-bound}
Let \(n\in \mathbb{N_+}\) be even, \(0<c<2/3\), $\beta>0$ and $H\le n^{\beta}$. Consider the MOEA/D with standard bitwise mutation for maximizing \(\LF'_{\varepsilon}\). Then with probability at least
\[
1-(H+1)\exp\left(-\tfrac{1}{48}n^{1-\frac32c}\right)-(H+1)\exp\left(-\tfrac{1}{72}{n}\right),
\]
\(P\) is not an additive \(\varepsilon\)-approximation within the first \((H+1)\lfloor cn\ln n\rfloor\) function evaluations. 
\end{theorem}

\begin{proof}
For \(i\in[0..H]\), let \(X_i^t\) denote the solution at the \(t\)-th iteration, w.r.t. the \(i\)-th subproblem, and let \(Y_i^t\) denote its offspring. From Lemma~\ref{lem:low-good-init}, we know that with probability at least 
\begin{equation}
\label{eq:init-low-prob}
    1- (H+1)\exp\left(-\tfrac{1}{72}{n}\right),
\end{equation}
for all \(i\in[0..H]\), we have \(|(X_i^0)'|_1>n'/3\). In the following, we consider the process starting from this initialization. 

From Lemma~\ref{lem:early-large-drop-prefix}, we know that with probability at least 
\begin{equation}
\begin{aligned}
1-\sum_{i=0}^{H}\exp\left(
-\tfrac{1}{8}|(X_i^0)'|_1n^{-\frac32c}\right) 
&>
1-(H+1)\exp\left(-\tfrac{1}{8}\cdot \tfrac 13n'\cdot n^{-\frac32c}\right) \\
&=1- (H+1)\exp\left(-\tfrac{1}{48}n^{1-\frac32c}\right), 
\end{aligned}
\label{eq:low-one-bits}
\end{equation}
for all \(i\in[0..H]\) and all \(t< \lfloor cn\ln n \rfloor\), \[
\min\left\{|(X_i^t)'|_1,\ |(Y_i^t)'|_1\right\}>\tfrac{1}{12}n^{1-\frac 32c}.
\]
Noting that \(P\subseteq\bigcup_{i=0}^{H}\{X_i^0\}\cup\bigcup_{t=0}^{\lfloor cn\ln n\rfloor-1}
\bigcup_{i=0}^{H}\{Y_i^t\}\) within the first \(\lfloor cn\ln n\rfloor\) iterations, we know that \eqref{eq:low-one-bits} is also a probability lower bound for the event that any solution \(x\) in \(P\) has \(|x'|_1>\tfrac{1}{12}n^{1-\frac 32c}>0\), which makes \(P\) not an additive \(\varepsilon\)-approximation of \(\LF'_\varepsilon\) from Lemma~\ref{lem:approx-condition}. Together with \eqref{eq:init-low-prob}, we obtain this theorem. 
\end{proof}

\jl{Note that Theorems~\ref{theo:MOEAD-runtime} and~\ref{thm:tch-runtime} give upper bounds on the expected runtime of the MOEA/D with the weighted-sum and Tchebycheff decompositions, respectively, conditional on high-probability events, whereas Theorem~\ref{theo:ws-tch-lower-bound} gives a
runtime lower bound that holds with high probability. To establish
the tightness of these upper bounds, we need lower bounds on the
expected runtime conditional on the same respective events.
In fact, Theorem~\ref{theo:ws-tch-lower-bound} allows us to easily
derive a lower bound on the expected runtime conditional on any
high-probability event. Let \(T''''\) denote the number of function evaluations until \(P\) first becomes an additive \(\varepsilon\)-approximation. Theorem~\ref{theo:ws-tch-lower-bound} gives $\Pr\left[T''''\le (H+1)\lfloor cn\ln n\rfloor\right] = o(1)$. Let $T_0= (H+1)\lfloor cn\ln n\rfloor$. Then for any event \(\mathcal E\) with probability \(1-o(1)\), Markov's inequality~\cite[Lemma 1.6.7]{Doerr20probtools} gives \begin{equation*}
   \begin{split}
     E[T''''\mid\mathcal E]
&\ge T_0\Pr[T''''>T_0\mid\mathcal E]=T_0\left(1-\frac{\Pr[\{T''''\le T_0\}\cap \mathcal{E}]}
{\Pr[\mathcal E]}\right)\\
&\ge T_0\left(1-\frac{\Pr[T''''\le T_0]}
{\Pr[\mathcal E]}\right)=(1-o(1))T_0=\Omega(Hn\ln n).
   \end{split}
\end{equation*}
Thus, we obtain the following corollary.}

\begin{corollary}
\label{cor:conditional-expect-ws-tch-lower-bound}
Let \(n\in \mathbb{N_+}\) be even, $\beta>0$ and $H\le n^{\beta}$. Consider the MOEA/D with standard bitwise mutation for maximizing \(\LF'_{\varepsilon}\). Then, conditional on any event that happens with probability \(1-o(1)\), the expected number of function evaluations required for \(P\) to become an additive \(\varepsilon\)-approximation is \(\Omega(Hn\log n)\).
\end{corollary}

Corollary~\ref{cor:conditional-expect-ws-tch-lower-bound} shows that, for any constant $\beta>0$ and $H=O(n^\beta)$, \jl{conditional on any high-probability event}, the \MOD requires \jl{$\Omega(Hn\log n)$ expected function evaluations} to reach an additive $\varepsilon$-approximation. This matches the \jl{conditional expected runtime} upper bounds $O(Hn\log n)$ established for the weighted-sum decomposition with $H=\Omega(\log n) \cap O(n^{\gamma})$ for any constant $\gamma>0$ in Theorem~\ref{theo:MOEAD-runtime} and for the Tchebycheff decomposition with $H=\Omega(\sqrt n\log n) \cap O(n^\alpha)$ for any constant $\alpha>1/2$ in Theorem~\ref{thm:tch-runtime}, respectively. Consequently, the weighted-sum decomposition achieves a runtime of $\Theta(n\log^2 n)$, while the Tchebycheff decomposition achieves $\Theta(n^{3/2}\log^2 n)$. \jl{These bounds are asymptotically smaller than the existing} $O(n^2\log n)$ \jl{runtime upper bounds} for the NSGA-II, NSGA-III, SMS-EMOA, and SPEA2~\cite{LiZZD25}.

As discussed in Section~\ref{ssec:existing-moead-runtime}, existing runtime analyses for the standard MOEA/D do not provide matching upper and lower bounds. Our results provide the first tight bound of runtime for the standard MOEA/D.

\jl{Our results also highlight the importance of the external archive in the design of the MOEA/D. From Lemma~\ref{lem:approx-condition}, an additive $\varepsilon$-approximation requires at least $n/2+1$ solutions with distinct values of $|x'|_1$. For the weighted-sum decomposition, Theorem~\ref{theo:ws-global-values} shows that the subproblem optima alone cannot provide such an approximation, regardless of the number of subproblems. For the Tchebycheff decomposition, without an external archive, at least $n/2+1$ subproblems are necessary to achieve such an approximation, and Theorem~\ref{theo:ws-tch-lower-bound} yields a runtime lower bound of $\Omega(n^2\log n)$ with high probability (for polynomially bounded $H$). The external archive thus allows the MOEA/D to preserve diverse solutions generated during the optimization process and achieve a good approximation with substantially fewer subproblems.}

\section{Conclusion}\label{sec:con}
In this work, we provided the first systematic theoretical approximation guarantees of the standard MOEA/D. By analyzing its performance on the $\LF'_{\eps}$ benchmark, we rigorously established, \jl{conditional on high-probability events}, the expected runtimes required to achieve an additive $\eps$-approximation. We proved a matching runtime bound of $\Theta(Hn\log n)$ for the \MOD. This bound holds for the canonical weighted-sum decomposition when $H=\Omega(\log n)\cap O(n^{\gamma})$ (for constant $\gamma>0$), yielding an expected runtime of $\Theta(n\log^2 n)$ (using $\Theta(\log n)$ subproblems). Similarly, it holds for the Tchebycheff decomposition when $H=\Omega(\sqrt n \log n) \cap O(n^{\alpha})$ (for constant $\alpha>1/2$), yielding an expected runtime of $\Theta(n^{3/2}\log^2 n)$ (using $\Theta(\sqrt n \log n)$ subproblems). This is the first matching runtime bound for the standard \MOD framework.

\jl{Our findings show that the conditional expected runtime bounds for the MOEA/D with either decomposition method are asymptotically smaller than the $O(n^2\log n)$ runtime upper bound established for non-dominated sorting algorithms (such as the NSGA-II, NSGA-III, SMS-EMOA, and SPEA2) to achieve the same $\varepsilon$-approximation on this benchmark.} Furthermore, the analysis technique for the Tchebycheff decomposition (which considers the process before the reference point $z^*$ is fixed) enabled us to obtain a tighter runtime bound on the \OMM benchmark of $O(n^{3/2}\log^2 n)$, compared to the previously established $O(n^2\log n)$ bound.

\jl{We note that the very recent work~\cite{DoerrEKM26} has investigated the effect of co-evolutionary solution exchange on the efficiency of the MOEA/D in covering the Pareto front.} Investigating the effect of \jl{co-evolutionary solution exchange and} other variation operators, such as crossover, on the approximation efficiency of the MOEA/D is an interesting direction for future work.

\subsection*{Acknowledgments}
This work was supported by Guangdong Basic and Applied Basic Research Foundation (Grant No. 2025A1515011936), National Natural Science Foundation of China (Grant No. 62306086), and Xinjiang Tianshan Innovative Research Team (2025D14009). 
This research benefited from the support of the FMJH Program PGMO.

\bibliographystyle{alpha}
\bibliography{ich_master,alles_ea_master,rest}

\end{document}